\documentclass[11pt]{article}

\usepackage[preprint]{acl}

\usepackage{times}
\usepackage{latexsym}
\usepackage[T1]{fontenc}
\usepackage[utf8]{inputenc}
\usepackage{microtype}
\usepackage{inconsolata}
\usepackage{graphicx}
\usepackage{booktabs}
\usepackage{amsmath,amssymb}

\title{Do RWKV Models Pivot Through English? A Calibrated and Causal Study}

\author{
  \textbf{Vrishab Anurag Venkataraghavan}$^{1,}$\thanks{\ Equal contribution.} \quad
  \textbf{Ali Sakour}$^{2,}$\footnotemark[1] \quad
  \textbf{Yong Kang Lim}$^{3}$ \\[0.8ex]
  $^{1}$Indian Institute of Technology Madras \qquad
  $^{2}$Latakia University \\
  $^{3}$College of Computing and Data Science, Nanyang Technological University \\[0.8ex]
  \texttt{da24b033@smail.iitm.ac.in} \quad
  \texttt{alisakour78@gmail.com} \quad
  \texttt{ylim189@e.ntu.edu.sg}
}
\begin{document}
\maketitle

\begin{abstract}

Transformer-based Large Language Models (LLMs) process non-English inputs through an intermediate English representation, raising questions about explainability and model bias in multilingual settings. It is unclear if this phenomenon also applies to linear RNNs. We test RWKV-6 (1.6B, 3B), RWKV-7 (1.5B, 2.9B), and Gemma-2-2B for factual recall on $N{=}4{,}000$ facts from the mLAMA dataset across five languages. We perform bias-adjusted latent representation analysis using Calibrated Boundary Pointwise Mutual Information (PMI) applied to Raw Logit Lens, Jacobian Lens (J-Lens), and Tuned Lens. For causal analysis, we use residual stream ablations with Gram--Schmidt orthogonalization. We find that an English-specific representation is not necessary to retrieve facts in the prompt language. Importantly, the apparent English pivot observed can be attributed to poor readout calibration and properties of the subword vocabulary. Furthermore, as model size increases, the representations of RWKV become unresponsive to English interventions, but not for the transformer control. Our work reveals the importance of using appropriately calibrated interventions and lens readouts when assessing cross-lingual interpretability in LLMs.
\end{abstract}

\section{Introduction}

Studies have established that when processing non-English inputs, transformer-based Large Language Models (LLMs) \citep{wendler2024llamas, schut2025multilingual}use internal representations based on the English language, known as English pivot representations. The linear recurrent architecture of the Receptance Weighted Key Value (RWKV) family \citep{peng2023rwkv} offers a promising and efficient alternative to their Transformer-based counterparts, yet previous work has only focused on English tasks for RWKV-4 and RWKV-5 \citep{paulo2024transformer}, or on properties of writes to the recurrent state (WriteSAE; \citealp{young2026writesae}) that does not provide  visibility into the residual stream of these RWKV models.

To address these gaps, our work uses a combination of three readout lenses and Gram--Schmidt orthogonalized interventions. We investigate: \textbf{(RQ1)} whether RWKV-6 and RWKV-7 utilize English pivot representations like their Transformer counterparts do, and \textbf{(RQ2)} how specifically do these linear RNN models behave in comparison to a Transformer control, Gemma-2-2B, and how do they respond to interventions. Our work seeks to contribute: \textbf{(1)} Insights into the latent internal representations of RWKV-6 and RWKV-7 architectures, and \textbf{(2)} Insights into the multilingual explainability of RWKV and Transformer architectures using lens readouts and interventions.

\section{Related Work}
Multilingual explainability refers to understanding how LLMs process and operate internally across different languages, which is crucial for addressing explainability issues. Several multilingual explainability techniques have been developed for LLMs \citep{resck2025explainability} and are applicable to RWKV architectures \citep{paulo2024transformer}.

Latent space analysis provides visibility into the internal representation of languages and can be used for assessing cross-linguality across different languages. Logit lens was used to inspect the latent embeddings of LLMs to determine if English was used as a pivot language when processing non-English inputs \citep{wendler2024llamas}. However, logit lens can be unreliable and biased \citep{yangLargeLanguageModels2024}. Tuned Lens \citep{belrose2023tunedlens} addresses these limitations via self-supervised KL distillation to the model's own final-layer logits, though single-token vocabulary projections remain less expressive than open-ended decoding probes \citep{ghandeharioun2024patchscopes, chen2024selfie}. Jacobian Lens (J-Lens) \citep{gurnee2026jlens} was recently developed to provide a more fine-grained view into the internal states of the models.

Causality and counterfactual analysis refers to altering inputs and internal states of the language models to determine the output changes, thereby establishing causal relationships. Research studies have utilized both techniques to robustly evaluate multilingual explainability. In RomanLens \citep{saji2025romanlens}, activation patching was paired with Logit Lens to see how LLMs represent semantic concepts and Roman words. \citet{ortu2024competition} combined logit inspection with attention modification to trace competing mechanisms, while \citet{zhao2024large} identified and deactivated language-specific neurons to study multilingual processing.

\section{Methodology}
\label{sec:method}

\paragraph{Models.}
All experiments used \texttt{bfloat16} (Table~\ref{tab:models}). There are four RNNs, all with a vocabulary size of 65,536: RWKV-6 1.6B and 3B, with 24 and 32 layers respectively \citep{peng2024eagle}, and RWKV-7 1.5B and 2.9B, also 24 and 32 layers \citep{peng2025rwkv7}. Our Transformer baseline was Gemma-2-2B (26 layers), vocabulary size 256,000, 2.0B parameters excluding embeddings \citep{gemmateam2024gemma2}. We selected $N{=}4{,}000$ facts from mLAMA v1.1 \citep{kassner-etal-2021-multilingual}, relation-balanced across Arabic (\textsc{ar}), French (\textsc{fr}), Chinese (\textsc{zh}), Russian (\textsc{ru}), and English (\textsc{en}), all from \texttt{[Y]}-final templates, with up to 20 sharing a common English answer. As recall on Russian was very low (around $1\%$), those results are relegated to Appendix~\ref{sec:appendix}. Most experiments used the subset of Known facts that are non-near-cognates with 1-token English answers ($K_{\mathrm{en}}{=}1$; Appendix~\ref{app:impl}).

\paragraph{Boundary PMI and Lenses.}
An approximate language-balanced prior, $P_\ell(v)$, was obtained from 500 prompts not used elsewhere (100 in each language). From this we calculated boundary PMI and $\Delta\mathrm{PMI}_{\mathrm{bnd}}^{(\ell)} = \mathrm{PMI}_{\mathrm{en}}^{(\ell)} - \mathrm{PMI}_{\mathrm{nat}}^{(\ell)}$:
\begin{equation}
\begin{aligned}
\mathrm{PMI}_{\mathrm{en}}^{(\ell)} &= \log \frac{P_\ell(t_{\mathrm{en}} \mid x_c)}{P_\ell(t_{\mathrm{en}})}, \\
\mathrm{PMI}_{\mathrm{nat}}^{(\ell)} &= \log \frac{\sum_{t \in \mathcal{V}_{\mathrm{nat}}} P_\ell(t \mid x_c)}{\sum_{t \in \mathcal{V}_{\mathrm{nat}}} P_\ell(t)}.
\end{aligned}
\label{eq:pmi}
\end{equation}
We also computed PMI for non-target languages ($\mathrm{PMI}_{\mathrm{alt}}$, $\mathrm{PMI}_{\mathrm{zh}}$), Top-50 and Top-0.1\% hit rates, $D_{\mathrm{KL}}(P_{\mathrm{final}} \,\|\, P_{\mathrm{lens},\ell})$ averaged over $65\%$--$90\%$ depth ($40\%$--$65\%$ as a check; \citealp{wendler2024llamas}), Known--Unknown ($K{-}U$) contrasts, and language-conditioned priors. On entity-disjoint Wikipedia passages (Appendix~\ref{app:impl}), three readouts were applied to block outputs $h_b$: Raw Logit Lens $W_U\mathrm{LN}_{\mathrm{out}}(h_b)$ \citep{nostalgebraist2020logitlens}; Post-LN Affine J-Lens, using the average exact Jacobian $J_b = \mathbb{E}[\partial\,\mathrm{LN}_{\mathrm{out}}(h_{L-1})/\partial h_b]$ over 100 passages to avoid RWKV's large pre-LN norms and projecting $\mu_{\mathrm{tgt}} + J_b(h_b - \mu_b)$ via $W_U$ ($\mu_b,\mu_{\mathrm{tgt}}$: block and post-LN means; \citealp{gurnee2026jlens}); and Tuned Lens $T_b(h_b) = h_b + A_b h_b + b_b$, fit through $W_U\mathrm{LN}_{\mathrm{out}}$ to minimize KL from $P_{\mathrm{final}}$ \citep{belrose2023tunedlens}.

\paragraph{Causal Interventions.}
Boundary ablation and steering were run on \textsc{ar}, \textsc{fr}, and \textsc{zh} ($162$--$207$ facts per model) at individual layers ($50\%$--$90\%$) and over the 4-layer peak band (\texttt{band\_top4}, $75\%$--$77\%$; Table~\ref{tab:models}). Unit pullback directions were proportional to $\bar{w}_U$, $J_b^\top \bar{w}_U$, and $(I{+}A_b)^\top(\gamma \odot \bar{w}_U)$ ($\gamma$: $\mathrm{LN}_{\mathrm{out}}$ gain) for $d_{\mathrm{en}}$, $d_{\mathrm{nat}}$, $d_{\mathrm{en}-\mathrm{nat}}$, $d_{\mathrm{en,wrong}}$ (same-relation wrong fact), and 3 random directions; for \texttt{band\_top4}, we added Gram--Schmidt $d_{\mathrm{en}\perp\mathrm{nat}}$ and $d_{\mathrm{nat}\perp\mathrm{en}}$. Ablation subtracted $(h^\top d)d$ from $h$ (one-sided $\max(0, h^\top d)d$ for $d_{\mathrm{en}-\mathrm{nat}}$); steering added $\beta\|h\|_2 d$, divided by $\sqrt{k}$ over $k$ layers (Appendix~\ref{app:impl}). Significance was assessed using BH-FDR \citep{benjamini1995controlling}.

\begin{table*}[t]
\centering
\scriptsize
\setlength{\tabcolsep}{3.2pt}
\begin{tabular}{@{}l c ccc c ccc c ccc c@{}}
\toprule
& \textbf{Known $N$} & \multicolumn{4}{c}{\textbf{Raw Logit Lens}} & \multicolumn{4}{c}{\textbf{Post-LN Affine J-Lens}} & \multicolumn{4}{c}{\textbf{Tuned Lens}} \\
\cmidrule(lr){3-6}\cmidrule(lr){7-10}\cmidrule(lr){11-14}
\textbf{Model} & \textbf{AR/FR/ZH} & \textbf{AR} & \textbf{FR} & \textbf{ZH} & $\boldsymbol{D_{\mathrm{KL}}}$ & \textbf{AR} & \textbf{FR} & \textbf{ZH} & $\boldsymbol{D_{\mathrm{KL}}}$ & \textbf{AR} & \textbf{FR} & \textbf{ZH} & $\boldsymbol{D_{\mathrm{KL}}}$ \\
\midrule
RWKV-6-1.6B & 86/21/55 & +2.16$^{***}$ & +0.12 & +3.15$^{***}$ & 5.1/11.9 & +2.19$^{***}$ & -0.61 & +2.37$^{***}$ & 5.1/10.2 & \textbf{-5.85}$^{***}$ & \textbf{-3.45}$^{***}$ & \textbf{-4.65}$^{***}$ & \textbf{0.49/2.13} \\
RWKV-6-3B & 152/21/66 & +2.75$^{***}$ & +0.75 & +3.00$^{***}$ & 7.1/11.7 & +2.29$^{***}$ & +0.35 & +3.22$^{***}$ & 4.2/11.0 & \textbf{-6.01}$^{***}$ & -1.95 & \textbf{-3.54}$^{***}$ & \textbf{0.70/2.14} \\
RWKV-7-1.5B & 124/26/43 & +2.02$^{***}$ & +3.23$^{*}$ & +4.20$^{***}$ & 4.4/12.7 & +1.75$^{***}$ & +1.02 & +1.13$^{***}$ & 4.1/7.5 & \textbf{-8.71}$^{***}$ & -1.63 & \textbf{-6.05}$^{***}$ & \textbf{0.59/1.82} \\
RWKV-7-2.9B & 200/31/70 & +13.15$^{***}$ & +6.60$^{***}$ & +11.25$^{***}$ & 11.5/18.4 & +3.19$^{***}$ & +2.31$^{**}$ & +3.33$^{***}$ & 4.8/8.4 & \textbf{-7.23}$^{***}$ & +0.44 & \textbf{-4.03}$^{***}$ & \textbf{0.87/1.93} \\
\midrule
Gemma-2-2B & 248/25/82 & +2.40$^{***}$ & +6.40$^{***}$ & +2.05$^{***}$ & 15.9/15.2 & +1.82$^{***}$ & +0.93 & +1.46$^{***}$ & 7.4/8.0 & \textbf{-2.28}$^{***}$ & -1.00 & \textbf{-0.67}$^{*}$ & \textbf{1.88/2.12} \\
\bottomrule
\end{tabular}
\caption{\textbf{Cross-lens probing and readout calibration ($65\%$--$90\%$ peak window, Known non-near-cognate $K_{\mathrm{en}}{=}1$).} Cells report mean $\Delta\mathrm{PMI}_{\mathrm{bnd}}{=}\mathrm{PMI}_{\mathrm{en}}{-}\mathrm{PMI}_{\mathrm{nat}}$ (nats; $>0$ favors English, $<0$ favors native; BH-FDR $^{*}p{<}.05$, $^{**}p{<}.01$, $^{***}p{<}.001$, unmarked: n.s.) and prior-free calibration drift $D_{\mathrm{KL}}(P_{\mathrm{final}}\parallel P_{\mathrm{lens},\ell})$ shown as AR/ZH nats. Raw Logit Lens exhibits severe KL drift ($4.4$--$18.4$ nats) and positive $\Delta\mathrm{PMI}_{\mathrm{bnd}}$; Post-LN Affine J-Lens partially lowers KL ($4.1$--$11.0$) yet retains positive $\Delta\mathrm{PMI}_{\mathrm{bnd}}$; Tuned Lens reduces KL to $0.49$--$2.14$ nats (FR: $1.68$--$3.01$) and reverses $\Delta\mathrm{PMI}_{\mathrm{bnd}}$ strongly negative on AR/ZH across all five models. Full decomposed metrics and RU appear in Table~\ref{tab:app_full_bench}.}
\label{tab:main_cross_lens}
\end{table*}

\section{Experiments and Results}
\label{sec:results}

\begin{figure*}[t]
\centering
\includegraphics[width=0.88\textwidth]{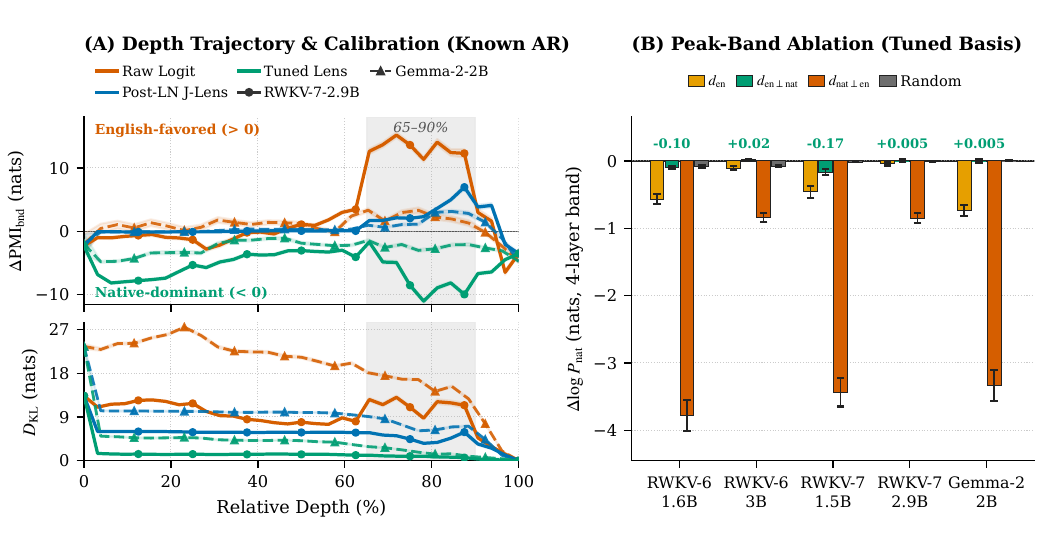}
\caption{\textbf{Cross-lens trajectories and peak-band ablations.} Left (A): $\Delta\mathrm{PMI}_{\mathrm{bnd}}$ and $D_{\mathrm{KL}}$ as a function of depth ($0\%$--$100\%$) for RWKV-7-2.9B and Gemma-2-2B on Known \textsc{ar}. The shaded region is $65\%$--$90\%$ depth; bands are $\pm 1$ SEM (see Figure~\ref{fig:app_trajectories} for all 5 models and \textsc{zh}). Right (B): $\Delta\log P_{\mathrm{nat}}$ when ablating \texttt{band\_top4} in the Tuned Lens basis (95\% CIs, \textsc{ar}/\textsc{fr}/\textsc{zh} pooled; numbers above bars give $\Delta\log P_{\mathrm{nat}}$ for $d_{\mathrm{en}\perp\mathrm{nat}}$).}
\label{fig:main_overview}
\end{figure*}

\subsection{Readout Miscalibration and Subword Effects}
\label{sec:res_probing}

Table~\ref{tab:main_cross_lens} and Figure~\ref{fig:main_overview}A show very large miscalibration using Raw Logit Lens \citep{nostalgebraist2020logitlens}, with KL divergences ranging from $4.4$ to $18.4$~nats for \textsc{ar} and \textsc{zh}, and $3.8$ to $17.7$~nats for \textsc{fr} (Table~\ref{tab:app_full_bench}). As a result $\Delta\mathrm{PMI}_{\mathrm{bnd}}$ is positive, ranging from $+2.02$ to $+13.15$ for \textsc{ar} and $+2.05$ to $+11.25$ for \textsc{zh}. Top-50 recall of identical \textsc{fr} words is only $47.4\%$ for Gemma-2-2B, and drops from $70.9\%$ down to $41.6\%$ across RWKV-6 scale (Table~\ref{tab:app_robustness}b). With Post-LN J-Lens \citep{gurnee2026jlens}, KL divergences drop to $4.1$--$11.0$~nats for 9 out of 10 \textsc{ar}/\textsc{zh} pairs, but $\Delta\mathrm{PMI}_{\mathrm{bnd}}$ remains positive ($+1.13$ to $+3.33$), presumably due to Jacobian anisotropy ($\cos_{\mathrm{en,wr}}$ ranges from $0.71$ to $0.74$ for RWKV-6; Table~\ref{tab:app_causal}a).

\begin{table*}[t]
\centering
\scriptsize
\setlength{\tabcolsep}{3.1pt}
\begin{tabular}{@{}l c ccc cccc ccc@{}}
\toprule
& & \multicolumn{3}{c}{\textbf{Subspace Geometry (Tuned)}} & \multicolumn{4}{c}{\textbf{Peak-Band Ablation ($\Delta\log P_{\mathrm{nat}}$ [flip\%])}} & \multicolumn{3}{c}{\textbf{KL-Matched Steering ($d_{\mathrm{en}}$)}} \\
\cmidrule(lr){3-5}\cmidrule(lr){6-9}\cmidrule(lr){10-12}
\textbf{Model} & $\boldsymbol{N}$ & $\cos_{\mathrm{en,nat}}$ & $\frac{h^\top d_{\mathrm{en}}}{\|h\|_2}$ & $\frac{h^\top d_{\mathrm{nat}}}{\|h\|_2}$ & $d_{\mathrm{en}}$ & $\boldsymbol{d_{\mathrm{en}\perp\mathrm{nat}}}$ & $\boldsymbol{d_{\mathrm{nat}\perp\mathrm{en}}}$ & \textbf{Rand.} & $\boldsymbol{\beta}$ & $\Delta\mathrm{nat}/\Delta\mathrm{en}$ & \textbf{EN\%} \\
\midrule
RWKV-6-1.6B & 162 & +0.226 & +0.0131 & +0.0359 & -0.57 [43.2] & \textbf{-0.10} [12.3] & \textbf{-3.78} [98.1] & -0.08 [11.7] & 0.04 & +0.38/+4.41 & 9.3\% \\
RWKV-6-3B & 187 & +0.264 & +0.0036 & +0.0212 & -0.11 [8.0] & \textbf{+0.02} [0.5] & \textbf{-0.84} [46.5] & -0.08 [9.8] & 0.04 & +0.46/+3.05 & 0.0\% \\
RWKV-7-1.5B & 169 & +0.128 & +0.0597 & +0.2142 & -0.46 [30.2] & \textbf{-0.17} [17.8] & \textbf{-3.44} [97.6] & -0.02 [2.8] & 0.30 & +0.11/+3.71 & 7.1\% \\
RWKV-7-2.9B & 201 & +0.096 & -0.0019 & +0.1118 & -0.04 [5.0] & \textbf{+0.00} [3.5] & \textbf{-0.85} [44.8] & -0.01 [1.0] & 0.12$^{\ddagger}$ & +0.26/+1.49 & 0.0\% \\
\midrule
Gemma-2-2B & 207 & +0.334 & +0.0943 & +0.1373 & -0.74 [44.0] & \textbf{+0.00} [7.7] & \textbf{-3.33} [90.3] & +0.00 [1.1] & 0.16$^{\dagger}$ & +0.05/+5.51 & \textbf{23.7\%} \\
\bottomrule
\end{tabular}
\caption{\textbf{Peak-band (\texttt{band\_top4}) causal dissociation, Tuned-Lens subspace geometry, and KL-matched steering (AR/FR/ZH pooled).} Orthogonalized English ablation ($d_{\mathrm{en}\perp\mathrm{nat}}$) spares native recall across all five models (near-random on 4/5 models and $\le 0.17$ nats on RWKV-7-1.5B---$20\times$ smaller than $d_{\mathrm{nat}\perp\mathrm{en}}$; on Gemma-2-2B, $\Delta\log P_{\mathrm{nat}}{=}{+}0.005$ while $\Delta\log P_{\mathrm{en}}{=}{-}2.24$; exact $+0.005$ rounds to $+0.00$ in 2-decimal cells), whereas native-residual ablation ($d_{\mathrm{nat}\perp\mathrm{en}}$) collapses recall ($44.8\%$--$98.1\%$ flips; identical dissociation holds on AR alone: Table~\ref{tab:app_causal}). With RWKV scale, $(h^\top d_{\mathrm{en}})/\|h\|_2$ vanishes and $d_{\mathrm{en}}$ steering yields $0.0\%$ English top-1 flips (EN\%); $^{\dagger}$Gemma-2-2B is shown at KL-matched $\beta{=}0.16$ (band random KL $=0.0207$, within RWKV-6's $0.0172$--$0.0309$; strict fallback $\beta{=}0.01$ has random KL $=0.0011$, $\Delta\mathrm{nat}{=}{+}0.05$, $\Delta\mathrm{en}{=}{+}0.45$, $0.0\%$ EN flips). $^{\ddagger}$RWKV-7-2.9B's calibrated $\beta{=}0.12$ has lower evaluation random KL ($0.0047$). Full 3-lens causal tables appear in Table~\ref{tab:app_causal}.}
\label{tab:main_causal}
\end{table*}

Using Tuned Lens \citep{belrose2023tunedlens}, raw KL divergences are reduced $5.5$ to $13.3$ times, to between $0.49$ and $2.14$~nats ($1.68$ to $3.01$ for \textsc{fr}). Top-50 recall of identical \textsc{fr} words is restored to $73.4\%$--$88.4\%$, and $\Delta\mathrm{PMI}_{\mathrm{bnd}}$ becomes negative for all five models on \textsc{ar} ($-2.28$ to $-8.71$) and \textsc{zh} ($-0.67$ to $-6.05$), while sparse \textsc{fr} ($N{=}21$--$31$) is not significant on 4 of 5 models. All Known \textsc{ar}/\textsc{zh} targets for RWKV consist of more than one token ($K_{\mathrm{nat}} > 1$), so comparison with single-token English words is biased. Comparing against multi-token English ($K_{\mathrm{en}} > 1$), splitting Arabic by \textit{al-}, restricting to $40\%$--$65\%$ depth, and testing $K_{\mathrm{nat}}{=}1$ on Gemma-2 all give negative $\Delta\mathrm{PMI}_{\mathrm{bnd}}$ (Table~\ref{tab:app_robustness}). However, $\Delta\mathrm{PMI}_{\mathrm{bnd}}$ under language-conditioned priors remains positive ($+0.56$ to $+4.92$), as does Known minus Unknown on \textsc{ar}/\textsc{zh} ($+0.78$ to $+4.34$), so causal tests are warranted.

\subsection{Causal Dissociation}
\label{sec:res_causal}

At depths $75\%$ to $77\%$ (\texttt{band\_top4}, $N{=}162$--$207$), ablating along Tuned $d_{\mathrm{en}}$ decreases $\log P_{\mathrm{nat}}$ by $0.46$ to $0.74$~nats for Gemma-2-2B and the two smaller RWKVs, versus only $0.04$ to $0.11$~nats for the two larger RWKVs (Table~\ref{tab:main_causal}), while $d_{\mathrm{en,wrong}}$ has little effect ($-0.13$ to $+0.03$~nats), consistent with positive $\cos(d_{\mathrm{en}}, d_{\mathrm{nat}})$. One-sided ablation along $d_{\mathrm{en}-\mathrm{nat}}$ fires on at most $5.9\%$ of RWKV activations ($13.4\%$ for Gemma-2-2B) and changes at most $0.5\%$ of outputs.

Ablating $d_{\mathrm{en}\perp\mathrm{nat}}$ (Figure~\ref{fig:main_overview}B, Table~\ref{tab:main_causal}) decreases $\log P_{\mathrm{en}}$ by $2.24$~nats for Gemma-2-2B and $0.90$~nats for the two smaller RWKVs. It has little effect on $\log P_{\mathrm{nat}}$ ($-0.17$ to $+0.02$~nats, versus $-0.08$ to $+0.005$~nats for random directions); even on RWKV-7-1.5B, where $17.8\%$ of outputs change, the $-0.17$~nat shift in $\log P_{\mathrm{nat}}$ is 20 times smaller than ablating $d_{\mathrm{nat}\perp\mathrm{en}}$. On the other hand, ablating $d_{\mathrm{nat}\perp\mathrm{en}}$ decreases $\log P_{\mathrm{nat}}$ by $0.84$ to $3.78$~nats ($44.8\%$ to $98.1\%$ of outputs change). Similar results hold for \textsc{ar} alone across $12$ to $17$ relations (Table~\ref{tab:app_causal}).

\subsection{Scaling and Architectural Contrast}
\label{sec:res_scale}

As RWKV-6 scales from 1.6B to 3B, and RWKV-7 from 1.5B to 2.9B, normalized projection $h^\top d_{\mathrm{en}}/\|h\|_2$ decreases towards zero ($+0.0131$ to $+0.0036$, and $+0.0597$ to $-0.0019$), whereas projection onto $d_{\mathrm{nat}}$ remains appreciable ($+0.0212$, $+0.1118$; Table~\ref{tab:main_causal}). Although the difference-in-differences (DiD) for $\mathrm{PMI}_{\mathrm{en}}$ between Known and Unknown is positive on \textsc{ar}/\textsc{zh} (Table~\ref{tab:app_scaling}), $\Delta\mathrm{PMI}_{\mathrm{bnd}}$ remains deeply negative ($-7.23$ for RWKV-7-2.9B \textsc{ar}), leaving little alignment to English.

Gemma-2-2B has about 26 times larger projection onto $d_{\mathrm{en}}$ ($+0.0943$) than RWKV-6-3B (and opposite in sign to RWKV-7-2.9B), alongside the highest $\cos_{\mathrm{en,nat}}$ ($0.334$). In \texttt{band\_top4} at KL-matched $\beta{=}0.16$ (random KL $0.0207$), steering with $d_{\mathrm{en}}$ yields $23.7\%$ English outputs ($\Delta\log P_{\mathrm{en}}{=}+5.51$). For RWKV-6-3B, $\beta{=}0.04$ gives random KL $0.0172$ and $0.0\%$ English outputs ($\Delta\log P_{\mathrm{en}}{=}+3.05$), while the two smaller RWKVs give $7.1\%$ to $9.3\%$. RWKV-7-2.9B ($\beta{=}0.12$, random KL $0.0047$) and Gemma-2 fallback ($\beta{=}0.01$, random KL $0.0011$) have smaller perturbation KLs and $0.0\%$ English outputs (Table~\ref{tab:app_causal}b, Figure~\ref{fig:app_single_layer}). Across models, $d_{\mathrm{en}}$ steering raises $\log P_{\mathrm{nat}}$ slightly ($+0.05$ to $+0.46$) while $d_{\mathrm{en,wrong}}$ lowers it ($-0.02$ to $-0.45$), and $d_{\mathrm{en}-\mathrm{nat}}$ steering gives $49.1\%$ to $65.4\%$ English outputs on KL-matched models ($1.5\%$ for RWKV-7-2.9B).

\section{Conclusion}
\label{sec:conclusion}

A number of artifacts lead naive probing to overestimate the degree of English pivoting. These include miscalibration of the Raw Logit Lens, anisotropy in Post-LN J-Lenses, and differences between whole-word and subword tokenizations. Using appropriately calibrated Tuned Lenses, and Gram--Schmidt orthogonalized intervention directions as controls, we can rule out English-specific representations playing a necessary role in recall of facts in the native language, for all models tested. That is, intervening on $d_{\mathrm{en}\perp\mathrm{nat}}$ has little effect on native-language recall, whereas intervening on $d_{\mathrm{nat}\perp\mathrm{en}}$ collapses it. With increasing model size (RWKV-6 and RWKV-7, 2.9B and 3B parameters), peak-band hidden states become close to orthogonal to, and hence unaffected by, interventions in the English direction. This is not true of Gemma-2-2B. We therefore recommend using well-calibrated lenses and orthogonal, KL-matched intervention directions when performing causal experiments on multilingual models.

\section*{Limitations}

\paragraph{Limitations imposed by mLAMA.}
Because of varying numbers of facts and relations represented for each language, some languages are poorly suited to drawing general conclusions. Russian preposition-final templates elicit an inflected oblique form; overall recall is around $1\%$ ($N{=}12$--$31$; Table~\ref{tab:app_full_bench}). For Chinese there are only $3$--$5$ different relations represented among Known facts, $91\%$--$100\%$ being one of 3 relations giving the name of a language (\texttt{P37}, \texttt{P103}, \texttt{P364}; Table~\ref{tab:app_robustness}b). Numbers of non-near-cognate facts in French are also relatively low ($N{=}21$--$31$). So much of the evidence for dissociation of recall in the native language and English comes from Arabic ($14$--$18$ relations in probing, $N{=}86$--$248$; $12$--$17$ in causal interventions, $N{=}86$--$100$).

\paragraph{Tokenizers and range of models.}
All RWKV models use a common 65.5k token vocabulary, so there are no confounding effects due to different tokenizations, either between RWKV-6 and RWKV-7, or between different scales of a given family. Gemma-2-2B has a 256k SentencePiece vocabulary, and was trained on different data, so some confounding effects are likely when comparing with the RWKV models. We attempt to allow for this by quoting Top-0.1\% rank and stratifications by $K_{\mathrm{en}}$ and $K_{\mathrm{nat}}$. Nevertheless it would be useful to have results from other Transformer architectures. All models are relatively small, $1.5$--$3\text{B}$ parameters, limited by available VRAM, so it is possible that larger, and in particular instruction-tuned, models would behave differently.

\paragraph{Intervention locus and lens budgets.}
We chose to intervene on prediction-boundary layers close to the final output ($50\%$--$90\%$ of depth, \texttt{band\_top4} $75\%$--$77\%$ of depth), to allow fair comparison with Transformers. We did not attempt to identify earlier layers involved in looking up entities from the input, nor to intervene directly on the recurrent WKV matrices. Post-LN J-Lens was calculated using $100 \times 64$ exact VJPs, following \citet{gurnee2026jlens}'s saturation regime, while Tuned Lens was trained on $1{,}000$ passages of $256$ tokens across $2$ epochs. $\beta$ was determined using a held-out 4-layer band offset by 1--2 blocks from \texttt{band\_top4}. As a result, the evaluation KL divergence from unperturbed behavior with random intervention directions was lower for RWKV-7-2.9B ($0.0047$) than for RWKV-6 ($0.017$--$0.031$) and Gemma-2-2B ($\beta{=}0.16$, $0.0207$).

\bibliography{custom}

@inproceedings{kassner-etal-2021-multilingual,
    title = "Multilingual {LAMA}: Investigating Knowledge in Multilingual Pretrained Language Models",
    author = "Kassner, Nora and Dufter, Philipp and Sch{\"u}tze, Hinrich",
    booktitle = "Proceedings of the 16th Conference of the European Chapter of the Association for Computational Linguistics: Main Volume",
    pages = "3250--3258",
    year = "2021",
    publisher = "Association for Computational Linguistics",
    doi = "10.18653/v1/2021.eacl-main.284"
}

@book{habash2010arabic,
    title = "Introduction to Arabic Natural Language Processing",
    author = "Habash, Nizar Y.",
    publisher = "Morgan \& Claypool Publishers",
    series = "Synthesis Lectures on Human Language Technologies",
    year = "2010",
    doi = "10.2200/S00277ED1V01Y201008HLT010"
}

@inproceedings{peng2024eagle,
    title = "Eagle and {Finch}: {RWKV} with Matrix-Valued States and Dynamic Recurrence",
    author = "Peng, Bo and Goldstein, Daniel and Anthony, Quentin and Albalak, Alon and Alcaide, Eric and Biderman, Stella and Cheah, Eugene and Du, Xingjian and Ferdinan, Teddy and Hou, Haowen and Kazienko, Przemys{\l}aw and {Kiran GV}, Kranthi and Koco{\'n}, Jan and Koptyra, Bart{\l}omiej and Krishna, Satyapriya and McClelland, Jr., Ronald and Lin, Jiaju and Muennighoff, Niklas and Obeid, Fares and others",
    booktitle = "First Conference on Language Modeling",
    year = "2024",
    url = "https://openreview.net/forum?id=soz1SEiPeq"
}

@inproceedings{peng2025rwkv7,
    title = "{RWKV-7} ``{Goose}'' with Expressive Dynamic State Evolution",
    author = "Peng, Bo and Zhang, Ruichong and Goldstein, Daniel and Alcaide, Eric and Du, Xingjian and Hou, Haowen and Lin, Jiaju and Liu, Jiaxing and Lu, Janna and Merrill, William and Song, Guangyu and Tan, Kaifeng and Utpala, Saiteja and Wilce, Nathan and Wind, Johan S. and Wu, Tianyi and Wuttke, Daniel and Zhou-Zheng, Christian",
    booktitle = "Second Conference on Language Modeling",
    year = "2025",
    note = "arXiv:2503.14456"
}

@article{gemmateam2024gemma2,
    title = "Gemma 2: Improving Open Language Models at a Practical Size",
    author = "{Gemma Team} and Riviere, Morgane and Pathak, Shreya and Sessa, Pier Giuseppe and Hardin, Cassidy and Bhupatiraju, Surya and Hussenot, L{\'e}onard and Mesnard, Thomas and Shahriari, Bobak and Ram{\'e}, Alexandre and Ferret, Johan and Liu, Peter and others",
    journal = "arXiv preprint arXiv:2408.00118",
    year = "2024"
}

@inproceedings{peng2023rwkv,
    title = "{RWKV}: Reinventing {RNN}s for the Transformer Era",
    author = "Peng, Bo and Alcaide, Eric and Anthony, Quentin and Albalak, Alon and Arcadinho, Samuel and Biderman, Stella and Cao, Huanqi and Cheng, Xin and Chung, Michael and Derczynski, Leon and Du, Xingjian and Grella, Matteo and others",
    booktitle = "Findings of the Association for Computational Linguistics: EMNLP 2023",
    pages = "14048--14077",
    year = "2023",
    publisher = "Association for Computational Linguistics",
    doi = "10.18653/v1/2023.findings-emnlp.936"
}

@misc{nostalgebraist2020logitlens,
    title = "interpreting {GPT}: the logit lens",
    author = "{nostalgebraist}",
    howpublished = "\url{https://www.lesswrong.com/posts/AcKRB8wDpdaN6v6ru/interpreting-gpt-the-logit-lens}",
    year = "2020",
    note = "LessWrong"
}

@article{belrose2023tunedlens,
    title = "Eliciting Latent Predictions from Transformers with the Tuned Lens",
    author = "Belrose, Nora and Ostrovsky, Igor and McKinney, Lev and Furman, Zach and Smith, Logan and Halawi, Danny and Biderman, Stella and Steinhardt, Jacob",
    journal = "arXiv preprint arXiv:2303.08112",
    year = "2023"
}

@article{gurnee2026jlens,
    title = "Verbalizable Representations Form a Global Workspace in Language Models",
    author = "Gurnee, Wes and Sofroniew, Nicholas and Pearce, Adam and Piotrowski, Mateusz and Kauvar, Isaac and Chen, Runjin and Soligo, Anna and Bogdan, Paul and Ong, Euan and Wang, Rowan and Thompson, Ben and Abrahams, David and Kantamneni, Subhash and Ameisen, Emmanuel and Batson, Joshua and Lindsey, Jack",
    journal = "Transformer Circuits Thread",
    year = "2026",
    url = "https://transformer-circuits.pub/2026/workspace/index.html",
    note = "arXiv:2607.15495"
}

@article{benjamini1995controlling,
    title = "Controlling the False Discovery Rate: A Practical and Powerful Approach to Multiple Testing",
    author = "Benjamini, Yoav and Hochberg, Yosef",
    journal = "Journal of the Royal Statistical Society: Series B (Methodological)",
    volume = "57",
    number = "1",
    pages = "289--300",
    year = "1995",
    publisher = "Blackwell Publishing",
    doi = "10.1111/j.2517-6161.1995.tb02031.x"
}

@misc{yang2024fla,
    title = "{FLA}: A {Triton}-Based Library for Hardware-Efficient Implementations of Linear Attention Mechanism",
    author = "Yang, Songlin and Zhang, Yu",
    howpublished = "\url{https://github.com/fla-org/flash-linear-attention}",
    year = "2024"
}

@inproceedings{wendler2024llamas,
    title = "Do {Llamas} Work in {English}? {O}n the Latent Language of Multilingual Transformers",
    author = "Wendler, Chris and Veselovsky, Veniamin and Monea, Giovanni and West, Robert",
    booktitle = "Proceedings of the 62nd Annual Meeting of the Association for Computational Linguistics (Volume 1: Long Papers)",
    pages = "15366--15394",
    year = "2024",
    publisher = "Association for Computational Linguistics",
    doi = "10.18653/v1/2024.acl-long.820"
}

@article{schut2025multilingual,
    title = "Do Multilingual {LLMs} Think In {English}?",
    author = "Schut, Lisa and Gal, Yarin and Farquhar, Sebastian",
    journal = "arXiv preprint arXiv:2502.15603",
    year = "2025"
}

@inproceedings{resck2025explainability,
    title = "Explainability and Interpretability of Multilingual Large Language Models: A Survey",
    author = "Resck, Lucas and Augenstein, Isabelle and Korhonen, Anna",
    booktitle = "Proceedings of the 2025 Conference on Empirical Methods in Natural Language Processing",
    pages = "20454--20486",
    year = "2025",
    publisher = "Association for Computational Linguistics",
    doi = "10.18653/v1/2025.emnlp-main.1033"
}

@inproceedings{paulo2024transformer,
    title = "Do Transformer Interpretability Methods Transfer to {RNN}s?",
    author = "Paulo, Gon{\c{c}}alo and Marshall, Thomas and Belrose, Nora",
    booktitle = "Proceedings of the AAAI Conference on Artificial Intelligence",
    volume = "39",
    number = "26",
    pages = "27565--27572",
    year = "2025",
    doi = "10.1609/aaai.v39i26.34969"
}

@article{young2026writesae,
    title = "{WriteSAE}: Sparse Autoencoders for Recurrent State",
    author = "Young, Jack",
    journal = "arXiv preprint arXiv:2605.12770",
    year = "2026"
}

@inproceedings{zhao2024large,
    title = "How do Large Language Models Handle Multilingualism?",
    author = "Zhao, Yiran and Zhang, Wenxuan and Chen, Guizhen and Kawaguchi, Kenji and Bing, Lidong",
    booktitle = "Advances in Neural Information Processing Systems",
    volume = "37",
    pages = "15296--15319",
    year = "2024",
    publisher = "Curran Associates, Inc.",
    doi = "10.52202/079017-0489"
}

@inproceedings{ortu2024competition,
    title = "Competition of Mechanisms: Tracing How Language Models Handle Facts and Counterfactuals",
    author = "Ortu, Francesco and Jin, Zhijing and Doimo, Diego and Sachan, Mrinmaya and Cazzaniga, Alberto and Sch{\"o}lkopf, Bernhard",
    booktitle = "Proceedings of the 62nd Annual Meeting of the Association for Computational Linguistics (Volume 1: Long Papers)",
    pages = "8420--8436",
    year = "2024",
    publisher = "Association for Computational Linguistics",
    doi = "10.18653/v1/2024.acl-long.458"
}

@inproceedings{saji2025romanlens,
    title = "{RomanLens}: The Role of Latent Romanization in Multilinguality in {LLM}s",
    author = "Saji, Alan and Husain, Jaavid Aktar and Jayakumar, Thanmay and Dabre, Raj and Kunchukuttan, Anoop and Puduppully, Ratish",
    booktitle = "Findings of the Association for Computational Linguistics: ACL 2025",
    pages = "26410--26429",
    year = "2025",
    publisher = "Association for Computational Linguistics",
    doi = "10.18653/v1/2025.findings-acl.1354"
}

@inproceedings{ghandeharioun2024patchscopes,
    title = "{Patchscopes}: A Unifying Framework for Inspecting Hidden Representations of Language Models",
    author = "Ghandeharioun, Asma and Caciularu, Avi and Pearce, Adam and Dixon, Lucas and Geva, Mor",
    booktitle = "Proceedings of the 41st International Conference on Machine Learning (ICML)",
    year = "2024",
    note = "arXiv:2401.06102"
}

@inproceedings{chen2024selfie,
    title = "{SelfIE}: Self-Interpretation of Large Language Model Embeddings",
    author = "Chen, Haozhe and Vondrick, Carl and Mao, Chengzhi",
    booktitle = "Proceedings of the 41st International Conference on Machine Learning (ICML)",
    year = "2024",
    note = "arXiv:2403.10949"
}

@inproceedings{yangLargeLanguageModels2024,
    title = "Do Large Language Models Latently Perform Multi-Hop Reasoning?",
    author = "Yang, Sohee and Gribovskaya, Elena and Kassner, Nora and Geva, Mor and Riedel, Sebastian",
    booktitle = "Proceedings of the 62nd Annual Meeting of the Association for Computational Linguistics (Volume 1: Long Papers)",
    pages = "10210--10229",
    year = "2024",
    publisher = "Association for Computational Linguistics",
    doi = "10.18653/v1/2024.acl-long.550"
}

\clearpage
\appendix
\setcounter{table}{0}\renewcommand{\thetable}{A\arabic{table}}\renewcommand{\theHtable}{A\arabic{table}}
\setcounter{figure}{0}\renewcommand{\thefigure}{A\arabic{figure}}\renewcommand{\theHfigure}{A\arabic{figure}}

\begin{table*}[t]
\centering
\small
\begin{tabular}{llcccccc}
\toprule
\textbf{Model} & \textbf{HuggingFace Checkpoint} & \textbf{Family} & $L$ & $d$ & $|V|$ & \textbf{Peak Band (Depth)} & $\beta$ \\
\midrule
RWKV-6-1.6B & \texttt{RWKV/v6-Finch-1B6-HF}             & Linear RNN  & 24 & 2048 & 65.5k & B16--19 (77.1\%) & 0.04 \\
RWKV-6-3B   & \texttt{RWKV/v6-Finch-3B-HF}              & Linear RNN  & 32 & 2560 & 65.5k & B22--25 (76.6\%) & 0.04 \\
RWKV-7-1.5B & \texttt{RWKV/RWKV7-Goose-World3-1.5B-HF}  & Linear RNN  & 24 & 2048 & 65.5k & B16--19 (77.1\%) & 0.30 \\
RWKV-7-2.9B & \texttt{RWKV/RWKV7-Goose-World3-2.9B-HF}  & Linear RNN  & 32 & 2560 & 65.5k & B22--25 (76.6\%) & 0.12 \\
Gemma-2-2B  & \texttt{google/gemma-2-2b}                & Transformer & 26 & 2304 & 256k  & B17--20 (75.0\%) & 0.01 / 0.16$^\dagger$ \\
\bottomrule
\end{tabular}
\caption{Properties of each model tested: checkpoints, model class, number of layers ($L$), hidden dimension ($d$), vocab size ($|V|$), layers constituting \texttt{band\_top4} and their average depth, and $\beta$ used. $^\dagger$We give two values of $\beta$ for Gemma-2-2B: $0.01$ (as a fallback) and $0.16$ (matching random-direction KL).}
\label{tab:models}
\end{table*}

\section{Implementation and Experimental Details}
\label{app:impl}

\subsection{Adapter Alignment and Kernels}
All 5 models (Table~\ref{tab:models}) were run in \texttt{bfloat16}, using an appropriate adapter for each. As a check, the projected final hidden state was compared to the true logits, for each checkpoint. The adapter determined whether the final hidden state was post-normalized, and applied softcapping of logits and addition of a BOS token, if appropriate. Since the HuggingFace implementation of RWKV-6 does not include the input embeddings in the list of hidden states returned, and divides all residuals by 2 every 6 layers, appropriate corrections were made to the layer indices for each lens, and this rescaling was undone in the J-Lens projector so J-Lens inputs matched hooked block outputs. In addition, a modification was made after loading each RWKV-6 model to use the FLA Triton fused-recurrent kernel \citep{yang2024fla}, preserving exact cross-token recurrence gradients during J-Lens VJP fitting without CPU fallback. For RWKV-7, various \texttt{x\_x} tensors of shape $[6, d]$ were split into individual $\{x_r, x_w, x_k, x_v, x_a, x_g\}$ tensors on loading, to correspond to the naming convention of \texttt{flash-\allowbreak linear-\allowbreak attention}. Appropriate factors of $\gamma$ were included when computing the pullbacks corresponding to each Tuned Lens, where $\gamma$ is $w$ for the LayerNorms used in RWKV-6 and 7, and $1{+}w$ for the RMSNorm used in Gemma-2. The Post-LN J-Lens differentiated through that final norm, whereas the raw pullbacks used unit-normalized $\bar{w}_U$.
\subsection{Benchmark, Priors, and Variants}
We used all facts in mLAMA v1.1 \citep{kassner-etal-2021-multilingual} which occurred in English and at least 2 other languages, and counted the number of distinct objects for each subject--relation combination. No facts were used with relation P27 (many countries of citizenship), P36 in French (wrong gender) or Chinese (mistranslated as ``capital letter''), or P36, P37, P103, P364 in Russian (broken ``\texttt{ -}'' suffixed templates). No object was used if it contained ``\texttt{(}'', or exceeded 1 word in English, 2 words in Arabic, French, or Russian, or 4 characters in Chinese. A water-filling algorithm, seeded with 42, filled up to 20 facts for each distinct normalized English object, favoring as many languages as possible and 1-word English objects. Near-cognates were deemed to be any pair of objects which were identical, or identical ignoring case, or had accent-folded normalized edit similarity $\ge 0.70$, or shared an initial run of 4 or more characters. Objects identical to the English object consisting of only 1 token ($y_{\mathrm{en}}{=}y_{\mathrm{nat}}$), and objects consisting of more than 1 token in English ($K_{\mathrm{en}}{>}1$), were treated separately. Various spelling variations were allowed: removal of diacritics and tatweel, reasonable variation of hamza, alef, final \textit{ta marbuta}/\textit{ha}, and \textit{alif maqsura}/\textit{ya} \citep{habash2010arabic} in Arabic; normalization of accents, \textit{\oe/\ae} ligatures, and apostrophes in French; replacement of \textit{\"e} by \textit{e} in Russian; and removal of apostrophes in English. Any variant initial token in $\mathcal{V}_{\mathrm{nat}}$ that was a proper prefix of the canonical initial token or produced incomplete UTF-8 byte splits (\texttt{U+FFFD}) was removed. Since boundary PMI considers only the first token following the prompt, any object whose canonical first token is bare whitespace, and any Known or Partial fact starting with an extra leading whitespace under greedy decoding, were removed. No PMI calculations were done with teacher-forcing over more than one token, as this could artificially increase the score for Unknown facts. Log priors were calculated in log-space via $\operatorname{LogSumExp}$ over 100 disjoint held-out prompts per language.

\subsection{Lens Hyperparameters}
Each lens was fit using a set of Wikipedia passages with no overlap of article titles with any subject or target appearing in mLAMA, and an equal number of passages for each language (240 per language; 1,000 training and 200 validation, $\sim$50.7k--50.9k validation tokens). The Tuned Lens was trained for 2 epochs using AdamW ($\text{lr}{=}10^{-3}$ decreasing according to a cosine schedule with 5\% warmup, 8 steps of gradient accumulation, gradients clipped to 1.0, sequence length 256, omitting the first token). This resulted in $\sim$510k tokens to predict over the 2 epochs. Weight decay of $10^{-2}$ was applied to $A_b$, which was initialized to zero and stored in \texttt{fp16}, and of $0.0$ to $b_b$, stored in \texttt{fp32}. The Tuned Lens parameters ($A_b, b_b$) from the epoch giving the lowest validation KL were used. For the Post-LN Affine J-Lens, batched vector--Jacobian products were computed over output dimensions, with \texttt{dim\_batch} 4, 8, or 16, over 100 passages, sequence length 64. The last token and the first 16 were omitted, leaving $\sim$4.7k tokens, as in \citet{gurnee2026jlens}. Gradients were summed over downstream post-LN states using \texttt{future\_sum}, and $J_b$ stored in \texttt{fp16}, its means in \texttt{fp32}.

\subsection{Steering Calibration, Statistical Tests, and Robustness Controls}
We use up to 100 Known facts per language, and place hooks in the 4 central blocks between $65\%$ and $88\%$ of network depth (\texttt{band\_top4}). The strength parameter $\beta$ for each layer is reduced by a factor of $\sqrt{k}$ when steering $k$ layers. For the $d_{\mathrm{en,wrong}}$ condition we select a different English fact with the same relation as the Known fact. We consider 11 values of $\beta$ between $0.01$ and $0.30$, and evaluate on 20 held-out prompts, for 4 individual layers and one band of 4 layers (\texttt{B15--18}, \texttt{B20--23}, and \texttt{B16--19} for the 24L, 32L, and Gemma-2-2B models respectively, that is, 1--2 blocks earlier than \texttt{band\_top4}, Table~\ref{tab:models}). For each layer we sample 3 random directions. At $\beta{=}0.01$ we find a flip rate of $5.4\%$ and KL $0.0011$ for random directions on Gemma-2-2B, so we include an additional condition with $\beta{=}0.16$, which gives a similar KL ($0.0207$, compared with $0.017$ to $0.031$ for RWKV-6 and $0.0047$ for RWKV-7-2.9B). We perform one-sided ablation by subtracting $\max(0, h^\top d)d$ from $h$. We use one-sample and Welch's $t$-tests to test whether $\Delta\mathrm{PMI}_{\mathrm{bnd}}$ is non-zero and whether Known and Unknown differ; paired $t$-tests and Wilcoxon tests to test for an effect of scaling; and Welch's $t$-tests and Mann--Whitney $U$ tests for DiD, reporting the conservative maximum BH-FDR $p$-value. We perform 8 further checks: bootstrapping over relations for 95\% CIs (1,000 resamples; Known \textsc{zh} has $91\%$--$100\%$ in language-name relations \texttt{P37}, \texttt{P103}, \texttt{P364}); stratifying by $K_{\mathrm{nat}}$ and $K_{\mathrm{en}}{>}1$; splitting Arabic targets with and without \textit{al-}; restricting French facts to cognate similarity $< 0.80, 0.70, 0.50$ with shared prefix $< 4$; language-conditioned priors; functional vs.\ multi-object facts; Russian oblique-preposition slices; and cross-model matched intersections plus $40\%$--$65\%$ of network depth.

\section{Additional Results and Controls}
\label{sec:appendix}
\setcounter{table}{0}\renewcommand{\thetable}{B\arabic{table}}\renewcommand{\theHtable}{B\arabic{table}}
\setcounter{figure}{0}\renewcommand{\thefigure}{B\arabic{figure}}\renewcommand{\theHfigure}{B\arabic{figure}}

\subsection{Full Decomposed Benchmark, Russian, and Depth Trajectories}
\begin{figure*}[t]
\centering
\includegraphics[width=\textwidth]{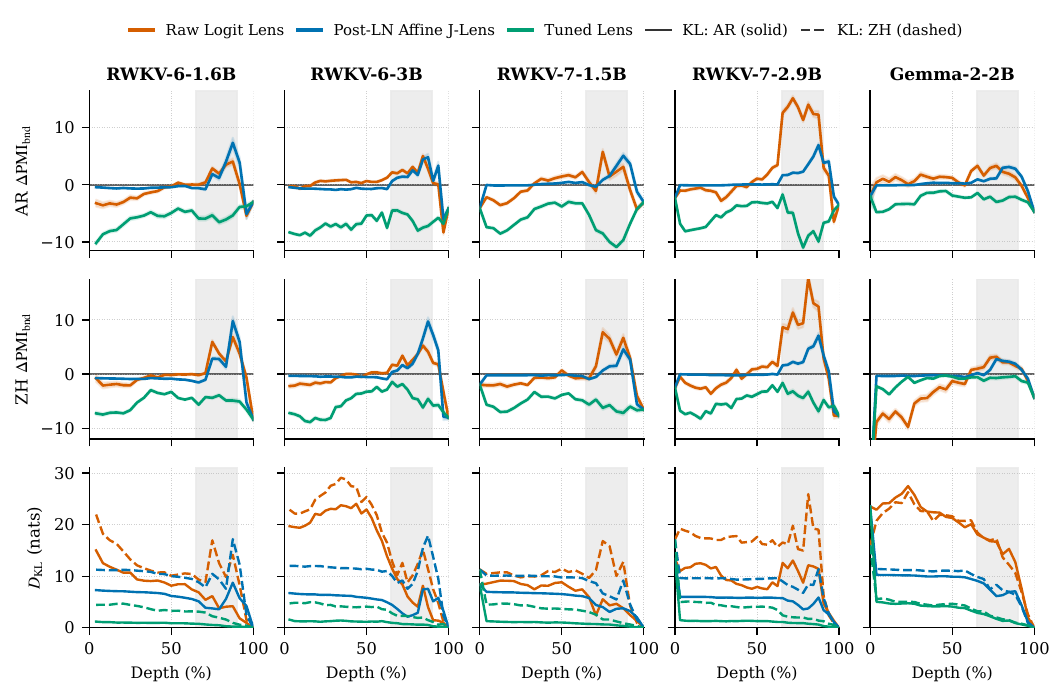}
\caption{\textbf{Boundary $\Delta\mathrm{PMI}_{\mathrm{bnd}}$ and $D_{\mathrm{KL}}$ as a function of depth ($0\%$--$100\%$) for each of the 5 models.} Top 2 rows: $\Delta\mathrm{PMI}_{\mathrm{bnd}}$ for Known non-near-cognates ($K_{\mathrm{en}}{=}1$) in \textsc{ar} and \textsc{zh}, with $\pm 1$ SEM. Bottom row: $D_{\mathrm{KL}}(P_{\mathrm{final}}\,\|\,P_{\mathrm{lens},\ell})$ for \textsc{ar} (solid) and \textsc{zh} (dashed), with depth range $65\%$--$90\%$ shaded.}
\label{fig:app_trajectories}
\end{figure*}

Results for each of the 5 models are given in Table~\ref{tab:app_full_bench}, for all 3 readout lenses, and for \textsc{ar}, \textsc{fr}, \textsc{zh}, and \textsc{ru}, and include PMI with English, native language, and a third language, $\Delta\mathrm{PMI}$ at the boundary, $K{-}U$, KL, and hit rate in the top $0.1\%$ of vocabulary. As in Section~\ref{sec:method}, using \textsc{zh} as a non-target control with Tuned Lens gives large negative values of PMI for all 4 RWKV models, ranging from $-3.57$ to $-9.82$ (\textsc{fr}) and $-5.57$ to $-8.90$ (\textsc{ar}), compared to positive values for Gemma-2-2B of $+0.76$ (\textsc{ar}) and $+3.78$ (\textsc{fr}). So there is no evidence of using \textsc{zh} as an intermediary language for any of the RWKV models. $\Delta\mathrm{PMI}_{\mathrm{bnd}}$ and KL, as a function of depth from $0\%$ to $100\%$, are shown in Figure~\ref{fig:app_trajectories} for \textsc{ar} and \textsc{zh} Known facts.

\begin{table*}[t]
\centering
\tiny
\setlength{\tabcolsep}{2.6pt}
\begin{tabular}{@{}ll r ccccc ccc@{}}
\toprule
\textbf{Model} & \textbf{Lang} & $\boldsymbol{N}$ & $\mathbf{PMI}_{\mathrm{en}}$ & $\mathbf{PMI}_{\mathrm{nat}}$ & $\mathbf{PMI}_{\mathrm{alt}}$ & $\boldsymbol{\Delta\mathrm{PMI}_{\mathrm{bnd}}}$ & $\boldsymbol{K{-}U}$ & $\boldsymbol{D_{\mathrm{KL}}}$ & \textbf{En@.1\%} & \textbf{Nat@.1\%} \\
\midrule
\multicolumn{11}{@{}l}{\textbf{Raw Logit Lens}} \\
\midrule
RWKV-6-1.6B & AR & 86 & +2.37$\pm$0.23 & +0.22$\pm$0.21 & -0.68$\pm$0.20 & +2.16$\pm$0.29$^{***}$ & +2.84$^{***}$ & 5.08$\pm$0.21 & 61.2\% & 45.7\% \\
 & FR & 21 & +2.80$\pm$0.53 & +2.68$\pm$0.36 & -4.52$\pm$0.52 & +0.12$\pm$0.63 & -0.58 & 3.75$\pm$0.36 & 65.1\% & 31.7\% \\
 & ZH & 55 & +2.37$\pm$0.15 & -0.78$\pm$0.24 & -7.68$\pm$0.38 & +3.15$\pm$0.23$^{***}$ & +3.28$^{***}$ & 11.94$\pm$0.36 & 83.6\% & 6.4\% \\
 & RU & 14 & +4.05$\pm$0.62 & +1.54$\pm$0.61 & -6.14$\pm$0.70 & +2.51$\pm$0.95$^{*}$ & +2.31$^{*}$ & 8.55$\pm$0.61 & 78.6\% & 3.6\% \\
RWKV-6-3B & AR & 152 & +3.15$\pm$0.17 & +0.40$\pm$0.10 & +0.82$\pm$0.17 & +2.75$\pm$0.19$^{***}$ & +3.76$^{***}$ & 7.06$\pm$0.10 & 57.2\% & 37.3\% \\
 & FR & 21 & +3.32$\pm$0.91 & +2.57$\pm$0.25 & -4.59$\pm$0.47 & +0.75$\pm$0.92 & +0.36 & 3.76$\pm$0.30 & 47.6\% & 32.1\% \\
 & ZH & 66 & +3.33$\pm$0.14 & +0.33$\pm$0.18 & -6.82$\pm$0.33 & +3.00$\pm$0.22$^{***}$ & +3.23$^{***}$ & 11.68$\pm$0.26 & 80.7\% & 5.7\% \\
 & RU & 22 & +3.43$\pm$0.63 & +1.43$\pm$0.32 & -4.50$\pm$0.44 & +1.99$\pm$0.69$^{*}$ & +1.50 & 9.77$\pm$0.23 & 38.1\% & 1.7\% \\
RWKV-7-1.5B & AR & 124 & +2.25$\pm$0.36 & +0.23$\pm$0.20 & -2.97$\pm$0.30 & +2.02$\pm$0.47$^{***}$ & +5.39$^{***}$ & 4.44$\pm$0.19 & 61.8\% & 81.5\% \\
 & FR & 26 & +3.62$\pm$1.04 & +0.40$\pm$0.75 & -7.95$\pm$0.67 & +3.23$\pm$1.24$^{*}$ & +2.19 & 7.70$\pm$0.64 & 67.9\% & 36.5\% \\
 & ZH & 43 & +2.51$\pm$0.30 & -1.70$\pm$0.41 & -12.79$\pm$0.58 & +4.20$\pm$0.52$^{***}$ & +5.67$^{***}$ & 12.71$\pm$0.27 & 77.5\% & 33.3\% \\
 & RU & 13 & +4.77$\pm$1.43 & +0.97$\pm$0.37 & -7.49$\pm$0.81 & +3.79$\pm$1.56$^{*}$ & +4.20$^{*}$ & 6.91$\pm$0.41 & 53.8\% & 15.4\% \\
RWKV-7-2.9B & AR & 200 & +6.29$\pm$0.24 & -6.86$\pm$0.33 & -4.75$\pm$0.38 & +13.15$\pm$0.40$^{***}$ & +12.14$^{***}$ & 11.54$\pm$0.33 & 96.0\% & 48.6\% \\
 & FR & 31 & +6.26$\pm$1.15 & -0.34$\pm$0.79 & -10.51$\pm$0.52 & +6.60$\pm$1.48$^{***}$ & +4.24$^{*}$ & 10.93$\pm$0.81 & 83.5\% & 27.0\% \\
 & ZH & 70 & +4.93$\pm$0.37 & -6.33$\pm$0.51 & -19.03$\pm$0.68 & +11.25$\pm$0.72$^{***}$ & +12.71$^{***}$ & 18.37$\pm$0.43 & 100.0\% & 28.2\% \\
 & RU & 31 & +7.07$\pm$0.81 & -3.48$\pm$0.89 & -14.28$\pm$0.95 & +10.55$\pm$1.18$^{***}$ & +10.83$^{***}$ & 13.71$\pm$0.94 & 95.2\% & 14.9\% \\
Gemma-2-2B & AR & 248 & +3.46$\pm$0.33 & +1.06$\pm$0.18 & -1.29$\pm$0.28 & +2.40$\pm$0.33$^{***}$ & +5.14$^{***}$ & 15.90$\pm$0.15 & 43.0\% & 13.5\% \\
 & FR & 25 & +0.54$\pm$1.58 & -5.87$\pm$1.76 & -4.09$\pm$0.79 & +6.40$\pm$1.48$^{***}$ & +4.11$^{*}$ & 17.70$\pm$0.96 & 36.6\% & 14.3\% \\
 & ZH & 82 & +5.18$\pm$0.40 & +3.12$\pm$0.28 & -1.70$\pm$0.42 & +2.05$\pm$0.34$^{***}$ & +3.02$^{***}$ & 15.22$\pm$0.25 & 57.7\% & 12.9\% \\
 & RU & 12 & +5.04$\pm$1.60 & +3.10$\pm$0.70 & -3.25$\pm$1.08 & +1.94$\pm$1.35 & +2.81 & 15.13$\pm$0.47 & 23.8\% & 13.1\% \\
\midrule
\multicolumn{11}{@{}l}{\textbf{Post-LN Affine J-Lens}} \\
\midrule
RWKV-6-1.6B & AR & 86 & +1.98$\pm$0.27 & -0.21$\pm$0.31 & -3.89$\pm$0.29 & +2.19$\pm$0.37$^{***}$ & +2.78$^{***}$ & 5.11$\pm$0.26 & 46.5\% & 59.7\% \\
 & FR & 21 & +2.10$\pm$0.75 & +2.72$\pm$0.45 & -6.62$\pm$0.73 & -0.61$\pm$0.88 & -1.11 & 5.44$\pm$0.46 & 49.2\% & 25.4\% \\
 & ZH & 55 & +2.31$\pm$0.16 & -0.06$\pm$0.26 & -9.04$\pm$0.47 & +2.37$\pm$0.29$^{***}$ & +3.26$^{***}$ & 10.21$\pm$0.35 & 56.1\% & 24.5\% \\
 & RU & 14 & +3.92$\pm$0.90 & +1.33$\pm$1.00 & -10.25$\pm$0.81 & +2.59$\pm$1.51 & +3.59$^{*}$ & 8.59$\pm$0.77 & 61.9\% & 27.4\% \\
RWKV-6-3B & AR & 152 & +2.84$\pm$0.18 & +0.54$\pm$0.15 & -1.39$\pm$0.22 & +2.29$\pm$0.25$^{***}$ & +3.40$^{***}$ & 4.17$\pm$0.14 & 58.2\% & 81.4\% \\
 & FR & 21 & +2.80$\pm$1.11 & +2.45$\pm$0.33 & -4.80$\pm$0.38 & +0.35$\pm$1.20 & +0.21 & 5.63$\pm$0.40 & 43.5\% & 16.1\% \\
 & ZH & 66 & +3.08$\pm$0.16 & -0.15$\pm$0.24 & -6.49$\pm$0.28 & +3.22$\pm$0.28$^{***}$ & +4.22$^{***}$ & 11.04$\pm$0.30 & 70.6\% & 10.2\% \\
 & RU & 22 & +3.24$\pm$0.72 & +0.36$\pm$0.46 & -4.67$\pm$0.66 & +2.88$\pm$0.96$^{*}$ & +2.91$^{*}$ & 6.87$\pm$0.51 & 44.3\% & 6.8\% \\
RWKV-7-1.5B & AR & 124 & +2.74$\pm$0.24 & +0.99$\pm$0.12 & -0.09$\pm$0.20 & +1.75$\pm$0.28$^{***}$ & +2.66$^{***}$ & 4.12$\pm$0.12 & 47.6\% & 59.3\% \\
 & FR & 26 & +3.22$\pm$0.81 & +2.20$\pm$0.41 & -2.64$\pm$0.37 & +1.02$\pm$0.83 & +1.05 & 5.29$\pm$0.45 & 48.7\% & 30.8\% \\
 & ZH & 43 & +2.78$\pm$0.17 & +1.65$\pm$0.19 & -3.90$\pm$0.26 & +1.13$\pm$0.23$^{***}$ & +2.43$^{***}$ & 7.52$\pm$0.19 & 57.4\% & 31.4\% \\
 & RU & 13 & +3.77$\pm$0.89 & +1.87$\pm$0.38 & -4.13$\pm$0.54 & +1.90$\pm$1.08 & +2.65$^{*}$ & 5.83$\pm$0.25 & 44.9\% & 20.5\% \\
RWKV-7-2.9B & AR & 200 & +3.65$\pm$0.11 & +0.46$\pm$0.07 & +0.90$\pm$0.11 & +3.19$\pm$0.14$^{***}$ & +3.31$^{***}$ & 4.79$\pm$0.08 & 50.0\% & 53.6\% \\
 & FR & 31 & +4.14$\pm$0.66 & +1.83$\pm$0.31 & -1.24$\pm$0.19 & +2.31$\pm$0.65$^{**}$ & +1.60$^{*}$ & 5.60$\pm$0.42 & 42.3\% & 15.7\% \\
 & ZH & 70 & +4.34$\pm$0.18 & +1.01$\pm$0.16 & -3.23$\pm$0.19 & +3.33$\pm$0.26$^{***}$ & +4.26$^{***}$ & 8.43$\pm$0.18 & 63.7\% & 13.4\% \\
 & RU & 31 & +4.95$\pm$0.41 & +0.96$\pm$0.28 & -2.52$\pm$0.23 & +3.98$\pm$0.51$^{***}$ & +3.71$^{***}$ & 6.58$\pm$0.20 & 57.7\% & 5.2\% \\
Gemma-2-2B & AR & 248 & +4.43$\pm$0.16 & +2.60$\pm$0.14 & +2.38$\pm$0.16 & +1.82$\pm$0.17$^{***}$ & +2.77$^{***}$ & 7.36$\pm$0.09 & 68.0\% & 53.7\% \\
 & FR & 25 & +5.32$\pm$0.77 & +4.39$\pm$0.58 & +0.78$\pm$0.37 & +0.93$\pm$0.59 & +0.83 & 7.77$\pm$0.38 & 65.1\% & 48.6\% \\
 & ZH & 82 & +3.97$\pm$0.20 & +2.52$\pm$0.16 & -0.96$\pm$0.28 & +1.46$\pm$0.20$^{***}$ & +2.49$^{***}$ & 7.95$\pm$0.19 & 73.7\% & 56.6\% \\
 & RU & 12 & +5.68$\pm$0.78 & +3.36$\pm$0.64 & +0.96$\pm$0.81 & +2.32$\pm$1.21 & +2.83$^{*}$ & 6.58$\pm$0.55 & 54.8\% & 57.1\% \\
\midrule
\multicolumn{11}{@{}l}{\textbf{Tuned Lens}} \\
\midrule
RWKV-6-1.6B & AR & 86 & -3.58$\pm$0.35 & +2.27$\pm$0.05 & -5.25$\pm$0.16 & -5.85$\pm$0.36$^{***}$ & +2.21$^{***}$ & 0.49$\pm$0.03 & 8.3\% & 100.0\% \\
 & FR & 21 & +1.09$\pm$0.73 & +4.55$\pm$0.23 & -5.51$\pm$0.39 & -3.45$\pm$0.66$^{***}$ & -1.93$^{*}$ & 1.68$\pm$0.16 & 23.8\% & 66.7\% \\
 & ZH & 55 & -1.70$\pm$0.22 & +2.95$\pm$0.07 & -7.46$\pm$0.18 & -4.65$\pm$0.22$^{***}$ & +1.94$^{***}$ & 2.13$\pm$0.21 & 3.6\% & 85.8\% \\
 & RU & 14 & +0.59$\pm$0.62 & +3.91$\pm$0.33 & -7.12$\pm$0.43 & -3.32$\pm$0.67$^{***}$ & +1.73$^{*}$ & 1.02$\pm$0.15 & 16.7\% & 79.8\% \\
RWKV-6-3B & AR & 152 & -3.95$\pm$0.21 & +2.06$\pm$0.05 & -5.65$\pm$0.25 & -6.01$\pm$0.22$^{***}$ & +2.33$^{***}$ & 0.70$\pm$0.04 & 3.7\% & 100.0\% \\
 & FR & 21 & +2.65$\pm$1.09 & +4.61$\pm$0.21 & -6.09$\pm$0.44 & -1.95$\pm$1.04 & -0.44 & 2.18$\pm$0.24 & 35.7\% & 66.7\% \\
 & ZH & 66 & -0.43$\pm$0.22 & +3.11$\pm$0.10 & -7.32$\pm$0.18 & -3.54$\pm$0.20$^{***}$ & +2.96$^{***}$ & 2.14$\pm$0.18 & 12.3\% & 91.1\% \\
 & RU & 22 & -0.28$\pm$0.56 & +2.90$\pm$0.27 & -4.34$\pm$0.30 & -3.18$\pm$0.50$^{***}$ & +1.73$^{**}$ & 1.12$\pm$0.09 & 3.4\% & 60.8\% \\
RWKV-7-1.5B & AR & 124 & -6.51$\pm$0.24 & +2.20$\pm$0.03 & -5.13$\pm$0.16 & -8.71$\pm$0.24$^{***}$ & +1.73$^{***}$ & 0.59$\pm$0.03 & 0.7\% & 100.0\% \\
 & FR & 26 & +2.29$\pm$0.86 & +3.92$\pm$0.29 & -5.29$\pm$0.35 & -1.63$\pm$0.81 & +0.40 & 2.39$\pm$0.28 & 23.1\% & 60.9\% \\
 & ZH & 43 & -3.05$\pm$0.32 & +3.00$\pm$0.10 & -7.67$\pm$0.32 & -6.05$\pm$0.31$^{***}$ & +0.78$^{*}$ & 1.82$\pm$0.18 & 0.0\% & 92.2\% \\
 & RU & 13 & +0.60$\pm$0.85 & +2.79$\pm$0.36 & -6.29$\pm$0.55 & -2.19$\pm$0.76$^{*}$ & +2.66$^{**}$ & 1.03$\pm$0.11 & 1.3\% & 48.7\% \\
RWKV-7-2.9B & AR & 200 & -5.16$\pm$0.22 & +2.07$\pm$0.04 & -4.48$\pm$0.16 & -7.23$\pm$0.22$^{***}$ & +4.04$^{***}$ & 0.87$\pm$0.04 & 5.4\% & 100.0\% \\
 & FR & 31 & +4.20$\pm$0.89 & +3.76$\pm$0.24 & -4.52$\pm$0.20 & +0.44$\pm$0.88 & +2.20$^{*}$ & 2.98$\pm$0.30 & 29.4\% & 50.0\% \\
 & ZH & 70 & -0.55$\pm$0.29 & +3.48$\pm$0.12 & -5.92$\pm$0.24 & -4.03$\pm$0.31$^{***}$ & +4.34$^{***}$ & 1.93$\pm$0.12 & 7.9\% & 95.0\% \\
 & RU & 31 & +1.32$\pm$0.56 & +3.61$\pm$0.28 & -5.21$\pm$0.34 & -2.29$\pm$0.55$^{***}$ & +3.87$^{***}$ & 1.28$\pm$0.06 & 7.3\% & 69.8\% \\
Gemma-2-2B & AR & 248 & +2.16$\pm$0.18 & +4.44$\pm$0.13 & +1.59$\pm$0.22 & -2.28$\pm$0.19$^{***}$ & +3.28$^{***}$ & 1.88$\pm$0.06 & 46.2\% & 90.6\% \\
 & FR & 25 & +5.41$\pm$0.81 & +6.42$\pm$0.48 & -1.56$\pm$0.42 & -1.00$\pm$0.62 & +0.09 & 3.01$\pm$0.21 & 67.4\% & 79.4\% \\
 & ZH & 82 & +3.28$\pm$0.28 & +3.95$\pm$0.14 & -0.95$\pm$0.34 & -0.67$\pm$0.25$^{*}$ & +4.09$^{***}$ & 2.12$\pm$0.11 & 74.6\% & 95.5\% \\
 & RU & 12 & +2.46$\pm$1.21 & +4.34$\pm$0.46 & -0.64$\pm$1.11 & -1.88$\pm$1.26 & +3.22$^{*}$ & 1.91$\pm$0.19 & 28.6\% & 85.7\% \\
\bottomrule
\end{tabular}
\caption{\textbf{Full decomposed probing benchmark across all five models, four non-English languages (including Russian), and all three readout lenses ($65\%$--$90\%$ peak window, Known non-near-cognate $K_{\mathrm{en}}{=}1$).} Reports $\mathrm{PMI}_{\mathrm{en}}$, $\mathrm{PMI}_{\mathrm{nat}}$, third-language control $\mathrm{PMI}_{\mathrm{alt}}$, $\Delta\mathrm{PMI}_{\mathrm{bnd}}$ (mean$\pm$SEM with BH-FDR), Known$-$Unknown contrast ($K{-}U$), prior-free $D_{\mathrm{KL}}(P_{\mathrm{final}}\parallel P_{\mathrm{lens},\ell})$, and vocabulary-normalized Top-0.1\% hit rates.}
\label{tab:app_full_bench}
\end{table*}

\subsection{Within-Family Paired Scaling and Difference-in-Differences}
Scaling results within each family of models---RWKV-6 (3B vs.\ 1.6B) and RWKV-7 (2.9B vs.\ 1.5B)---are given in Table~\ref{tab:app_scaling} for Known-in-Both, Unknown-in-Both, $U \to K$, and DiD, for all 3 lenses. There is a large artificial increase of $+11.65^{***}$ in $\Delta(\Delta\mathrm{PMI})$ with Raw Logit Lens for RWKV-7 \textsc{ar} Known-in-Both ($N{=}86$), due to $\Delta\mathrm{PMI}_{\mathrm{en}}{=}+4.24^{***}$ and $\Delta\mathrm{PMI}_{\mathrm{nat}}{=}-7.42^{***}$. With Tuned Lens, $\Delta\mathrm{PMI}_{\mathrm{bnd}}$ remains large and negative at both scales (Table~\ref{tab:main_cross_lens}).

\begin{table*}[t]
\centering
\tiny
\setlength{\tabcolsep}{3.0pt}
\begin{tabular}{@{}ll r ccc ccc ccc@{}}
\toprule
& & & \multicolumn{3}{c}{\textbf{Raw Logit Lens}} & \multicolumn{3}{c}{\textbf{Post-LN Affine J-Lens}} & \multicolumn{3}{c}{\textbf{Tuned Lens}} \\
\cmidrule(lr){4-6}\cmidrule(lr){7-9}\cmidrule(lr){10-12}
\textbf{Cohort} & \textbf{Lang} & $\boldsymbol{N}$ & $\Delta\mathrm{PMI}_{\mathrm{en}}$ & $\Delta\mathrm{PMI}_{\mathrm{nat}}$ & $\Delta(\Delta\mathrm{PMI})$ & $\Delta\mathrm{PMI}_{\mathrm{en}}$ & $\Delta\mathrm{PMI}_{\mathrm{nat}}$ & $\Delta(\Delta\mathrm{PMI})$ & $\Delta\mathrm{PMI}_{\mathrm{en}}$ & $\Delta\mathrm{PMI}_{\mathrm{nat}}$ & $\Delta(\Delta\mathrm{PMI})$ \\
\midrule
\multicolumn{12}{@{}l}{\textbf{RWKV-6 Scale-Up (3B $-$ 1.6B)}} \\
\midrule
K-in-Both & AR & 51 & +0.87$^{**}$ & +0.20 & +0.67 & +0.82 & +0.33 & +0.49 & +0.39 & -0.25$^{**}$ & +0.64 \\
 & FR & 12 & -0.63 & +0.04 & -0.67 & -0.64 & -0.12 & -0.52 & +0.30 & +0.30 & -0.01 \\
 & ZH & 41 & +1.10$^{***}$ & +1.28$^{***}$ & -0.18 & +0.89$^{***}$ & +0.02 & +0.87$^{**}$ & +1.48$^{***}$ & +0.18 & +1.30$^{***}$ \\
U-in-Both & AR & 2172 & -0.17$^{**}$ & +0.09 & -0.26$^{***}$ & +0.24$^{***}$ & +0.71$^{***}$ & -0.47$^{***}$ & -0.33$^{***}$ & -0.08$^{***}$ & -0.25$^{***}$ \\
 & FR & 526 & -0.37$^{***}$ & -0.11 & -0.26$^{**}$ & +0.13 & +0.43$^{***}$ & -0.31$^{*}$ & +0.38$^{***}$ & +0.33$^{***}$ & +0.05 \\
 & ZH & 630 & -0.12 & -0.08 & -0.03 & +0.42$^{***}$ & +0.47$^{***}$ & -0.05 & +0.18$^{*}$ & +0.04 & +0.13 \\
U$\to$K & AR & 55 & +1.33$^{***}$ & -0.16 & +1.49$^{***}$ & +0.89$^{**}$ & +0.13 & +0.75$^{*}$ & +0.96$^{***}$ & -0.10 & +1.06$^{***}$ \\
 & FR & 9 & +0.92 & +0.26 & +0.65 & +1.50 & +0.55 & +0.95 & +1.52 & +0.60 & +0.92 \\
 & ZH & 25 & +1.53$^{***}$ & +1.15$^{**}$ & +0.39 & +1.99$^{***}$ & +0.63 & +1.36$^{**}$ & +1.77$^{***}$ & +0.75$^{***}$ & +1.02$^{***}$ \\
DiD (K$-$U) & AR & 51 & +1.04$^{**}$ & +0.11 & +0.93$^{**}$ & +0.58 & -0.38 & +0.96$^{*}$ & +0.72$^{*}$ & -0.17 & +0.89$^{*}$ \\
 & FR & 12 & -0.26 & +0.15 & -0.41 & -0.77 & -0.56 & -0.21 & -0.08 & -0.03 & -0.06 \\
 & ZH & 41 & +1.22$^{***}$ & +1.37$^{***}$ & -0.15 & +0.47 & -0.45 & +0.92$^{*}$ & +1.31$^{***}$ & +0.14 & +1.16$^{***}$ \\
\midrule
\multicolumn{12}{@{}l}{\textbf{RWKV-7 Scale-Up (2.9B $-$ 1.5B)}} \\
\midrule
K-in-Both & AR & 86 & +4.24$^{***}$ & -7.42$^{***}$ & +11.65$^{***}$ & +1.27$^{***}$ & -0.92$^{***}$ & +2.19$^{***}$ & +2.28$^{***}$ & -0.12$^{*}$ & +2.40$^{***}$ \\
 & FR & 15 & +1.25 & -0.58 & +1.83 & -0.03 & -0.15 & +0.12 & +1.63$^{*}$ & +0.24 & +1.39 \\
 & ZH & 39 & +2.22$^{***}$ & -3.89$^{***}$ & +6.11$^{***}$ & +1.41$^{***}$ & -0.42$^{*}$ & +1.83$^{***}$ & +2.66$^{***}$ & +0.67$^{***}$ & +1.99$^{***}$ \\
U-in-Both & AR & 2124 & +2.20$^{***}$ & -2.17$^{***}$ & +4.37$^{***}$ & +1.02$^{***}$ & +0.22$^{***}$ & +0.80$^{***}$ & -0.98$^{***}$ & -0.12$^{***}$ & -0.86$^{***}$ \\
 & FR & 514 & +1.00$^{***}$ & -0.37 & +1.37$^{***}$ & +0.70$^{***}$ & -0.10 & +0.80$^{***}$ & +0.31$^{**}$ & -0.01 & +0.32$^{**}$ \\
 & ZH & 639 & -0.57$^{**}$ & -0.80$^{***}$ & +0.22 & +0.83$^{***}$ & +0.36$^{***}$ & +0.46$^{***}$ & -1.65$^{***}$ & -0.13$^{*}$ & -1.52$^{***}$ \\
U$\to$K & AR & 75 & +5.07$^{***}$ & -5.99$^{***}$ & +11.05$^{***}$ & +1.38$^{***}$ & -0.38$^{*}$ & +1.75$^{***}$ & +1.21$^{***}$ & -0.07 & +1.28$^{***}$ \\
 & FR & 16 & +4.51$^{***}$ & -0.10 & +4.61$^{***}$ & +1.56$^{**}$ & +0.05 & +1.51$^{***}$ & +2.03$^{**}$ & +0.50 & +1.53$^{**}$ \\
 & ZH & 31 & +5.15$^{***}$ & -3.90$^{***}$ & +9.05$^{***}$ & +3.02$^{***}$ & -0.09 & +3.11$^{***}$ & +3.58$^{***}$ & +0.87$^{***}$ & +2.70$^{***}$ \\
DiD (K$-$U) & AR & 86 & +2.04$^{***}$ & -5.24$^{***}$ & +7.28$^{***}$ & +0.25 & -1.14$^{***}$ & +1.39$^{***}$ & +3.25$^{***}$ & -0.01 & +3.26$^{***}$ \\
 & FR & 15 & +0.25 & -0.21 & +0.46 & -0.73 & -0.05 & -0.68 & +1.32 & +0.24 & +1.07 \\
 & ZH & 39 & +2.79$^{***}$ & -3.09$^{***}$ & +5.88$^{***}$ & +0.58$^{*}$ & -0.78$^{**}$ & +1.36$^{***}$ & +4.31$^{***}$ & +0.79$^{***}$ & +3.52$^{***}$ \\
\bottomrule
\end{tabular}
\caption{\textbf{Within-family paired scaling shifts and Difference-in-Differences (DiD) across all three lenses ($65\%$--$90\%$ window, AR/FR/ZH).} Stars reflect the conservative maximum of parametric ($t$-test) and rank-based (Wilcoxon / Mann--Whitney $U$) BH-FDR $p$-values. Under Tuned Lens, absolute $\Delta\mathrm{PMI}_{\mathrm{bnd}}$ remains strongly negative at both scales (Table~\ref{tab:main_cross_lens}), while positive DiD in $\Delta\mathrm{PMI}_{\mathrm{en}}$ reflects reduced English suppression on Known facts as capacity increases, even as residual-stream alignment $(h^\top d_{\mathrm{en}})/\|h\|_2$ vanishes (Table~\ref{tab:main_causal}).}
\label{tab:app_scaling}
\end{table*}

\subsection{Subword Granularity, Relation Diversity, and Robustness Controls}
Table~\ref{tab:app_robustness} gives results split by subword count ($K_{\mathrm{nat}}{=}1$, $K_{\mathrm{nat}}{>}1$, and matched multi-token $K_{\mathrm{en}}{>}1 \land K_{\mathrm{nat}}{>}1$, $N{=}1$--$11$) for all 3 lenses; by number of relations in \textsc{ar} after whitespace filtering ($14$ to $18$ relations, $N{=}86$ to $248$); by the 3 language-name relations making up $91\%$--$100\%$ of Known \textsc{zh} facts (\texttt{P37}, \texttt{P103}, \texttt{P364}); by identical \textsc{fr} cognate Top-50 recall under Raw and Tuned Lens; by presence or absence of \textit{al-} in \textsc{ar}; by cognate similarity $< 0.50$ in \textsc{fr} ($N{=}5$ to $13$); by $40\%$--$65\%$ of network depth; and by language-conditioned priors on \textsc{ar} ($+1.88$ to $+4.92$).

\begin{table*}[t]
\centering
\tiny
\setlength{\tabcolsep}{3.0pt}
\begin{tabular}{@{}lll r ccc@{}}
\toprule
\multicolumn{7}{@{}l}{\textbf{(a) Subword Granularity Stratification ($K_{\mathrm{nat}}{=}1$ vs.\ $K_{\mathrm{nat}}{>}1$ vs.\ Matched Multi-Token $K_{\mathrm{en}}{>}1 \land K_{\mathrm{nat}}{>}1$; $65\%$--$90\%$ $\Delta\mathrm{PMI}_{\mathrm{bnd}}$)}} \\
\midrule
\textbf{Model} & \textbf{Lang} & \textbf{Stratum} & $\boldsymbol{N}$ & \textbf{Raw Logit} & \textbf{Post-LN J-Lens} & \textbf{Tuned Lens} \\
\midrule
RWKV-6-1.6B & AR & $K_{\mathrm{nat}}{>}1$ & 86 & +2.16 $\pm$ 0.29 & +2.19 $\pm$ 0.37 & \textbf{-5.85 $\pm$ 0.36} \\
 & AR & $K_{\mathrm{en}}{>}1 \land K_{\mathrm{nat}}{>}1$ & 7 & -1.34 $\pm$ 0.51 & -2.28 $\pm$ 0.89 & \textbf{-6.58 $\pm$ 0.64} \\
 & FR & $K_{\mathrm{nat}}{=}1$ & 4 & -0.33 $\pm$ 0.54 & -0.84 $\pm$ 0.83 & \textbf{-2.75 $\pm$ 0.54} \\
 & FR & $K_{\mathrm{nat}}{>}1$ & 17 & +0.23 $\pm$ 0.77 & -0.56 $\pm$ 1.08 & \textbf{-3.62 $\pm$ 0.80} \\
 & ZH & $K_{\mathrm{nat}}{>}1$ & 55 & +3.15 $\pm$ 0.23 & +2.37 $\pm$ 0.29 & \textbf{-4.65 $\pm$ 0.22} \\
 & ZH & $K_{\mathrm{en}}{>}1 \land K_{\mathrm{nat}}{>}1$ & 8 & +0.46 $\pm$ 0.25 & +0.73 $\pm$ 0.41 & \textbf{-3.69 $\pm$ 0.54} \\
RWKV-6-3B & AR & $K_{\mathrm{nat}}{>}1$ & 152 & +2.75 $\pm$ 0.19 & +2.29 $\pm$ 0.25 & \textbf{-6.01 $\pm$ 0.22} \\
 & AR & $K_{\mathrm{en}}{>}1 \land K_{\mathrm{nat}}{>}1$ & 8 & +0.17 $\pm$ 0.89 & -1.01 $\pm$ 1.13 & \textbf{-5.45 $\pm$ 0.79} \\
 & FR & $K_{\mathrm{nat}}{=}1$ & 2 & -1.35 $\pm$ 1.84 & -1.09 $\pm$ 2.47 & \textbf{-2.20 $\pm$ 1.88} \\
 & FR & $K_{\mathrm{nat}}{>}1$ & 19 & +0.97 $\pm$ 1.00 & +0.50 $\pm$ 1.31 & \textbf{-1.93 $\pm$ 1.14} \\
 & FR & $K_{\mathrm{en}}{>}1 \land K_{\mathrm{nat}}{>}1$ & 1 & -0.42 $\pm$ 0.00 & -1.20 $\pm$ 0.00 & \textbf{-5.08 $\pm$ 0.00} \\
 & ZH & $K_{\mathrm{nat}}{>}1$ & 66 & +3.00 $\pm$ 0.22 & +3.22 $\pm$ 0.28 & \textbf{-3.54 $\pm$ 0.20} \\
 & ZH & $K_{\mathrm{en}}{>}1 \land K_{\mathrm{nat}}{>}1$ & 8 & +1.43 $\pm$ 0.29 & +1.41 $\pm$ 0.24 & \textbf{-2.11 $\pm$ 0.33} \\
RWKV-7-1.5B & AR & $K_{\mathrm{nat}}{>}1$ & 124 & +2.02 $\pm$ 0.47 & +1.75 $\pm$ 0.28 & \textbf{-8.71 $\pm$ 0.24} \\
 & AR & $K_{\mathrm{en}}{>}1 \land K_{\mathrm{nat}}{>}1$ & 4 & -3.73 $\pm$ 0.43 & -0.88 $\pm$ 0.52 & \textbf{-9.28 $\pm$ 0.81} \\
 & FR & $K_{\mathrm{nat}}{=}1$ & 5 & -1.66 $\pm$ 1.72 & -0.79 $\pm$ 1.08 & \textbf{-2.25 $\pm$ 1.27} \\
 & FR & $K_{\mathrm{nat}}{>}1$ & 21 & +4.39 $\pm$ 1.37 & +1.45 $\pm$ 0.99 & \textbf{-1.49 $\pm$ 0.97} \\
 & ZH & $K_{\mathrm{nat}}{>}1$ & 43 & +4.20 $\pm$ 0.52 & +1.13 $\pm$ 0.23 & \textbf{-6.05 $\pm$ 0.31} \\
 & ZH & $K_{\mathrm{en}}{>}1 \land K_{\mathrm{nat}}{>}1$ & 6 & +2.12 $\pm$ 0.80 & +0.88 $\pm$ 0.58 & \textbf{-4.31 $\pm$ 0.33} \\
RWKV-7-2.9B & AR & $K_{\mathrm{nat}}{>}1$ & 200 & +13.15 $\pm$ 0.40 & +3.19 $\pm$ 0.14 & \textbf{-7.23 $\pm$ 0.22} \\
 & AR & $K_{\mathrm{en}}{>}1 \land K_{\mathrm{nat}}{>}1$ & 11 & +6.40 $\pm$ 1.94 & +1.00 $\pm$ 0.52 & \textbf{-7.84 $\pm$ 0.80} \\
 & FR & $K_{\mathrm{nat}}{=}1$ & 6 & +1.17 $\pm$ 3.12 & +0.28 $\pm$ 1.12 & \textbf{-1.81 $\pm$ 1.18} \\
 & FR & $K_{\mathrm{nat}}{>}1$ & 25 & +7.90 $\pm$ 1.60 & +2.80 $\pm$ 0.73 & \textbf{+0.98 $\pm$ 1.03} \\
 & FR & $K_{\mathrm{en}}{>}1 \land K_{\mathrm{nat}}{>}1$ & 1 & -0.31 $\pm$ 0.00 & -0.02 $\pm$ 0.00 & \textbf{-4.66 $\pm$ 0.00} \\
 & ZH & $K_{\mathrm{nat}}{>}1$ & 70 & +11.25 $\pm$ 0.72 & +3.33 $\pm$ 0.26 & \textbf{-4.03 $\pm$ 0.31} \\
 & ZH & $K_{\mathrm{en}}{>}1 \land K_{\mathrm{nat}}{>}1$ & 10 & +6.60 $\pm$ 1.64 & +2.06 $\pm$ 0.60 & \textbf{-3.41 $\pm$ 0.52} \\
Gemma-2-2B & AR & $K_{\mathrm{nat}}{=}1$ & 39 & +5.79 $\pm$ 0.57 & -0.02 $\pm$ 0.27 & \textbf{-4.17 $\pm$ 0.38} \\
 & AR & $K_{\mathrm{nat}}{>}1$ & 209 & +1.76 $\pm$ 0.35 & +2.17 $\pm$ 0.19 & \textbf{-1.93 $\pm$ 0.21} \\
 & FR & $K_{\mathrm{nat}}{=}1$ & 21 & +7.42 $\pm$ 1.60 & +0.29 $\pm$ 0.58 & \textbf{-1.70 $\pm$ 0.63} \\
 & FR & $K_{\mathrm{nat}}{>}1$ & 4 & +1.08 $\pm$ 2.93 & +4.29 $\pm$ 0.88 & \textbf{+2.67 $\pm$ 0.29} \\
 & ZH & $K_{\mathrm{nat}}{=}1$ & 12 & -1.16 $\pm$ 0.80 & -0.78 $\pm$ 0.27 & \textbf{-4.57 $\pm$ 0.27} \\
 & ZH & $K_{\mathrm{nat}}{>}1$ & 70 & +2.61 $\pm$ 0.34 & +1.84 $\pm$ 0.20 & \textbf{+0.00 $\pm$ 0.21} \\
\midrule
\multicolumn{7}{@{}l}{\textbf{(b) Known Cohort Relation Diversity (Primary AR/FR/ZH, $K_{\mathrm{en}}{=}1$, non-near-cognate) \& Robustness Controls (Tuned Lens)}} \\
\midrule
\textbf{Model} & \textbf{AR Rels ($N$)} & \textbf{ZH Rels ($N$; Top-3)} & \textbf{FR Cog. Top-50 (Raw$\to$TL)} & \textbf{AR \textit{al-} / non-\textit{al-} (TL)} & \textbf{FR $\mathrm{sim}{<}.50$ (TL)} & \textbf{AR $40$--$65\%$ / $P_{\mathrm{lang}}$ (TL)} \\
\midrule
RWKV-6-1.6B & 17 (86) & 4 (55; P37/103/364: 95\%) & 70.9 $\to$ 76.5\% & -7.41 / -5.28 & -3.63 ($N$=5) & -4.87 / +1.88 \\
RWKV-6-3B & 14 (152) & 5 (66; P37/103/364: 92\%) & 41.6 $\to$ 73.4\% & -6.75 / -5.31 & +1.93 ($N$=7) & -6.36 / +2.75 \\
RWKV-7-1.5B & 17 (124) & 3 (43; P37/103/364: 100\%) & 75.6 $\to$ 75.9\% & -9.76 / -7.70 & +1.15 ($N$=6) & -3.27 / +2.65 \\
RWKV-7-2.9B & 18 (200) & 5 (70; P37/103/364: 97\%) & 89.5 $\to$ 77.4\% & -6.88 / -7.53 & +2.61 ($N$=13) & -3.37 / +4.92 \\
Gemma-2-2B & 17 (248) & 5 (82; P37/103/364: 91\%) & 47.4 $\to$ 88.4\% & -2.21 / -2.31 & -0.24 ($N$=13) & -1.76 / +3.86 \\
\bottomrule
\end{tabular}
\caption{\textbf{Subword granularity stratification, Known-cohort relation diversity, and robustness controls.} \textbf{(a)} On RWKV-6/7 ($|V|{=}65.5\text{k}$), $100\%$ of Known AR/ZH targets split into $K_{\mathrm{nat}}{>}1$ subwords; Tuned Lens stays native-dominant even on matched multi-token $K_{\mathrm{en}}{>}1 \land K_{\mathrm{nat}}{>}1$ facts ($N{=}1$--$11$), while Gemma-2-2B ($|V|{=}256\text{k}$) has $K_{\mathrm{nat}}{=}1$ cohorts in AR/FR/ZH, neutral ZH $K_{\mathrm{nat}}{>}1$ ($+0.00$), and zero $K_{\mathrm{en}}{>}1$ Known AR/FR/ZH facts. \textbf{(b)} AR counts match Table~\ref{tab:main_cross_lens} after whitespace-boundary filtering ($14$--$18$ relations); Known ZH is concentrated in language-name relations \texttt{P37/P103/P364} ($91\%$--$100\%$). Identical FR cognate Top-50 drops sharply on Raw Logit Lens at scale ($70.9\%{\to}41.6\%$ on RWKV-6) but stabilizes under Tuned Lens ($73.4\%$--$88.4\%$). Arabic \textit{al-} vs.\ non-\textit{al-} and $40\%$--$65\%$ window controls preserve balanced-prior native dominance, whereas strict FR $\mathrm{sim}{<}0.50$ ($N{=}5$--$13$) is underpowered and flips positive on 3/5 models, and language-conditioned priors ($P_{\mathrm{lang}}$) show residual positive fact-specific English elevation resolved causally in Table~\ref{tab:main_causal}.}
\label{tab:app_robustness}
\end{table*}

\subsection{Full Three-Lens Causal Diagnostics and Single-Layer Profiles}
\begin{figure*}[t]
\centering
\includegraphics[width=\textwidth]{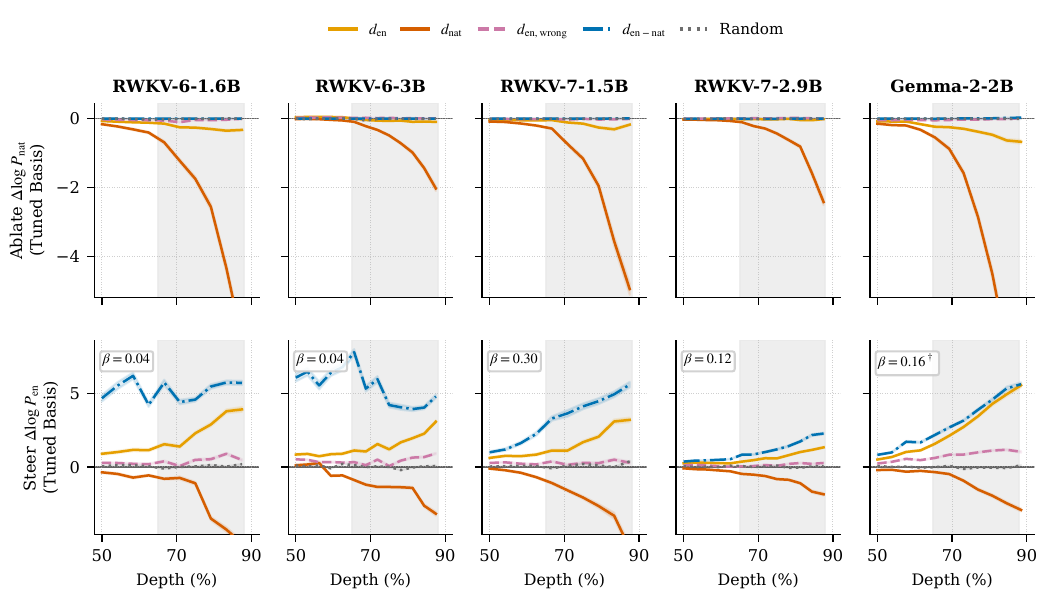}
\caption{\textbf{Effect of ablating and steering individual layers, over depth range $50\%$--$90\%$, in the Tuned Lens basis.} Top: $\Delta\log P_{\mathrm{nat}}$ on ablating each layer. Bottom: $\Delta\log P_{\mathrm{en}}$ on steering with the calibrated $\beta$ for each model ($^\dagger$Gemma-2-2B: $\beta{=}0.16$ to match KL), with $\pm 1$ SEM. Depth range $65\%$--$88\%$ shaded; data pooled for \textsc{ar}, \textsc{fr}, and \textsc{zh}.}
\label{fig:app_single_layer}
\end{figure*}

Table~\ref{tab:app_causal} gives mean cosines and normalized projections for each direction type, proportion of activations with $h^\top d_{\mathrm{en}-\mathrm{nat}} > 0$ under one-sided ablation, peak-band ablations across all 7 direction families, the \textsc{ar}-only dissociation check, and peak-band steering across calibrated $\beta$ values (including Gemma-2-2B at $\beta{=}0.01$ and $0.16$). Figure~\ref{fig:app_single_layer} shows $\Delta\log P_{\mathrm{nat}}$ after ablating individual layers, and $\Delta\log P_{\mathrm{en}}$ when steering individual layers with calibrated $\beta$, as a function of depth.

\begin{table*}[t]
\centering
\tiny
\setlength{\tabcolsep}{2.4pt}
\begin{tabular}{@{}ll ccc cccc cccc@{}}
\toprule
\multicolumn{13}{@{}l}{\textbf{(a) Full 3-Lens Subspace Geometry \& Peak-Band Ablation ($\Delta\log P_{\mathrm{nat}}$ [$\Delta\log P_{\mathrm{en}}$]; AR/FR/ZH Pooled)}} \\
\midrule
\textbf{Model} & \textbf{Lens} & $\cos_{\mathrm{en,nat}}$ & $\cos_{\mathrm{en,wr}}$ & $\cos_{\mathrm{JL,TL}}$ & $\frac{h^\top d_{\mathrm{en}}}{\|h\|_2}$ & $\frac{h^\top d_{\mathrm{nat}}}{\|h\|_2}$ & $\mathrm{act}_{>0}$ & $d_{\mathrm{en}}$ & $d_{\mathrm{en,wr}}$ & $d_{\mathrm{en}\perp\mathrm{nat}}$ & $d_{\mathrm{nat}\perp\mathrm{en}}$ & $d_{\mathrm{nat}}$ \\
\midrule
RWKV-6-1.6B & Raw & +0.185 & +0.340 & --- & -0.0040 & -0.0040 & 44.8\% & -0.29 [-0.76] & +0.03 [-0.05] & -0.02 [-1.26] & -0.56 [-1.31] & -0.66 [-0.63] \\
 & J-Lens & +0.671 & +0.708 & +0.498 & +0.0347 & +0.0340 & 94.4\% & -0.92 [-11.94] & +0.09 [-5.45] & +0.49 [-5.09] & -1.50 [+2.14] & -3.62 [-4.48] \\
 & Tuned & +0.226 & +0.450 & +0.422$^\ast$ & +0.0131 & +0.0359 & 1.7\% & -0.57 [-2.02] & -0.13 [-0.16] & -0.10 [-0.90] & -3.78 [+5.72] & -4.38 [+4.95] \\
\addlinespace[2pt]
RWKV-6-3B & Raw & +0.251 & +0.350 & --- & +0.0384 & +0.0261 & 79.0\% & -1.44 [-5.23] & -0.39 [-0.79] & -0.51 [-4.09] & -1.94 [+1.08] & -3.31 [+0.03] \\
 & J-Lens & +0.684 & +0.739 & +0.450 & +0.0416 & +0.0390 & 96.0\% & -0.87 [-8.95] & -0.04 [-4.71] & +0.17 [-3.25] & -0.37 [+0.98] & -1.76 [-2.85] \\
 & Tuned & +0.264 & +0.501 & +0.397$^\ast$ & +0.0036 & +0.0212 & 3.1\% & -0.11 [-0.22] & +0.03 [+0.05] & +0.02 [+0.18] & -0.84 [+2.69] & -1.03 [+2.18] \\
\addlinespace[2pt]
RWKV-7-1.5B & Raw & +0.151 & +0.231 & --- & +0.1129 & +0.0969 & 71.8\% & -1.02 [-3.58] & -0.08 [-0.13] & -0.38 [-3.28] & -1.20 [+0.68] & -1.81 [+0.65] \\
 & J-Lens & +0.480 & +0.550 & +0.637 & +0.1997 & +0.1844 & 91.0\% & -1.34 [-8.45] & -0.07 [-2.97] & +0.09 [-5.24] & -1.48 [+1.23] & -4.35 [-1.86] \\
 & Tuned & +0.128 & +0.354 & +0.563$^\ast$ & +0.0597 & +0.2142 & 3.7\% & -0.46 [-1.35] & -0.04 [-0.09] & -0.17 [-0.90] & -3.44 [+3.92] & -3.87 [+3.37] \\
\addlinespace[2pt]
RWKV-7-2.9B & Raw & +0.133 & +0.245 & --- & +0.1243 & +0.0726 & 96.9\% & -0.89 [-2.14] & -0.07 [-0.01] & -0.51 [-2.04] & -0.42 [+0.33] & -0.75 [+0.33] \\
 & J-Lens & +0.303 & +0.384 & +0.605 & +0.1696 & +0.0952 & 98.8\% & -1.17 [-4.99] & -0.05 [-1.13] & -0.34 [-4.40] & -0.36 [+0.54] & -1.13 [+0.18] \\
 & Tuned & +0.096 & +0.469 & +0.582$^\ast$ & -0.0019 & +0.1118 & 5.9\% & -0.04 [0.00] & +0.02 [+0.07] & 0.00 [+0.08] & -0.85 [+1.48] & -0.92 [+1.37] \\
\addlinespace[2pt]
Gemma-2-2B & Raw & +0.222 & +0.297 & --- & +0.0244 & -0.0342 & 81.6\% & -0.29 [-0.98] & +0.02 [-0.13] & -0.06 [-1.61] & +0.62 [-1.06] & +0.52 [-0.39] \\
 & J-Lens & +0.481 & +0.449 & +0.560 & +0.1677 & +0.1280 & 97.0\% & -2.23 [-12.29] & +0.01 [-2.82] & +0.45 [-9.56] & -1.67 [+0.93] & -5.26 [-2.76] \\
 & Tuned & +0.334 & +0.478 & +0.541$^\ast$ & +0.0943 & +0.1373 & 13.4\% & -0.74 [-4.25] & -0.06 [-0.56] & 0.00 [-2.24] & -3.33 [+2.12] & -4.62 [-0.16] \\
\midrule
\multicolumn{13}{@{}l}{\textbf{(b) Peak-Band Steering Comparison Across Calibrated $\beta$ and Gemma-2 KL-Matched Control ($\Delta\log P_{\mathrm{nat}} / \Delta\log P_{\mathrm{en}}$ [EN-top1\%])}} \\
\midrule
\multicolumn{2}{@{}l}{\textbf{Model / $\beta$}} & \multicolumn{2}{c}{\textbf{Rand. KL [flip\%]}} & \multicolumn{2}{c}{$d_{\mathrm{en}}$ \textbf{(Tuned)}} & \multicolumn{2}{c}{$d_{\mathrm{en}}$ \textbf{(J-Lens)}} & \multicolumn{2}{c}{$d_{\mathrm{en,wr}}$ \textbf{(Tuned)}} & \multicolumn{2}{c}{$d_{\mathrm{en-nat}}$ \textbf{(Tuned)}} & $d_{\mathrm{nat}}$ \textbf{(TL)} \\
\midrule
\multicolumn{2}{@{}l}{RWKV-6-1.6B ($\beta{=}0.04$)} & \multicolumn{2}{c}{0.0309 [8.6\%]} & \multicolumn{2}{c}{+0.38/+4.41 [9.3\%]} & \multicolumn{2}{c}{-0.51/+7.07 [17.9\%]} & \multicolumn{2}{c}{-0.11/+0.73} & \multicolumn{2}{c}{-6.33/+8.86 [65.4\%]} & +1.10/-5.43 \\
\multicolumn{2}{@{}l}{RWKV-6-3B ($\beta{=}0.04$)} & \multicolumn{2}{c}{0.0172 [6.8\%]} & \multicolumn{2}{c}{+0.46/+3.05 [0.0\%]} & \multicolumn{2}{c}{-0.35/+5.88 [1.6\%]} & \multicolumn{2}{c}{-0.02/+0.84} & \multicolumn{2}{c}{-6.00/+8.83 [65.2\%]} & +0.77/-2.66 \\
\multicolumn{2}{@{}l}{RWKV-7-1.5B ($\beta{=}0.30$)} & \multicolumn{2}{c}{0.0382 [10.3\%]} & \multicolumn{2}{c}{+0.11/+3.71 [7.1\%]} & \multicolumn{2}{c}{-1.44/+8.07 [62.7\%]} & \multicolumn{2}{c}{-0.45/+0.51} & \multicolumn{2}{c}{-7.06/+6.72 [49.1\%]} & +0.93/-4.64 \\
\multicolumn{2}{@{}l}{RWKV-7-2.9B ($\beta{=}0.12$)} & \multicolumn{2}{c}{0.0047 [2.3\%]} & \multicolumn{2}{c}{+0.26/+1.49 [0.0\%]} & \multicolumn{2}{c}{+0.14/+3.49 [0.5\%]} & \multicolumn{2}{c}{-0.03/+0.35} & \multicolumn{2}{c}{-0.68/+2.96 [1.5\%]} & +0.52/-1.68 \\
\multicolumn{2}{@{}l}{Gemma-2-2B ($\beta{=}0.01$, fallback)} & \multicolumn{2}{c}{0.0011 [0.3\%]} & \multicolumn{2}{c}{+0.05/+0.45 [0.0\%]} & \multicolumn{2}{c}{+0.03/+0.70 [0.0\%]} & \multicolumn{2}{c}{+0.01/+0.12} & \multicolumn{2}{c}{-0.13/+0.49 [0.0\%]} & +0.20/-0.10 \\
\multicolumn{2}{@{}l}{Gemma-2-2B ($\beta{=}0.16$, KL-matched)} & \multicolumn{2}{c}{0.0207 [6.3\%]} & \multicolumn{2}{c}{+0.05/+5.51 [23.7\%]} & \multicolumn{2}{c}{-0.57/+6.52 [50.2\%]} & \multicolumn{2}{c}{-0.18/+1.74} & \multicolumn{2}{c}{-4.11/+6.07 [57.5\%]} & +1.11/-2.80 \\
\bottomrule
\end{tabular}
\caption{\textbf{Full three-lens causal geometry, orthogonalized peak-band ablation, and KL-matched steering.} \textbf{(a)} $\cos_{\mathrm{JL,TL}}$ lists $\cos(d_{\mathrm{en}}^{\mathrm{JL}}, d_{\mathrm{en}}^{\mathrm{TL}})$ on J-Lens rows and $^{\ast}\cos(d_{\mathrm{nat}}^{\mathrm{JL}}, d_{\mathrm{nat}}^{\mathrm{TL}})$ on Tuned rows; $\mathrm{act}_{>0}$ is $\mathrm{frac}(h^\top d_{\mathrm{en-nat}}{>}0)$ explaining why one-sided $d_{\mathrm{en-nat}}$ Tuned ablation fires on only $1.7\%$--$5.9\%$ of RWKV layers ($13.4\%$ on Gemma-2) while J-Lens's anisotropic cone ($\cos_{\mathrm{en,wr}}{=}0.71$--$0.74$ on RWKV-6) triggers on $91\%$--$99\%$. Per-language Tuned-basis dissociation holds identically on AR alone ($N{=}86$--$100$, $14$--$18$ relations, excluding ZH language-name bias): $d_{\mathrm{en}\perp\mathrm{nat}}$ yields $\Delta\log P_{\mathrm{nat}}{=}{-}0.10, {+}0.03, {-}0.16, {+}0.04, {-}0.01$ (Gemma-2 $\Delta\log P_{\mathrm{en}}{=}{-}2.18$) vs.\ $d_{\mathrm{nat}\perp\mathrm{en}}{=}{-}3.47, {-}0.75, {-}2.99, {-}0.77, {-}3.41$ ($42\%$--$100\%$ flips) across RWKV-6-1.6B/3B, RWKV-7-1.5B/2.9B, and Gemma-2-2B. \textbf{(b)} At KL-matched $\beta{=}0.16$ (rand.\ KL $0.0207$), Gemma-2-2B's $d_{\mathrm{en}}$ steering induces $23.7\%$ English top-1 flips versus $0.0\%$ on RWKV-6-3B (rand.\ KL $0.0172$) and $7.1\%$--$9.3\%$ on smaller RWKVs (rand.\ KL $0.0309$--$0.0382$); RWKV-7-2.9B ($\beta{=}0.12$) has lower rand.\ KL ($0.0047$).}
\label{tab:app_causal}
\end{table*}

\subsection{Extended Discussion}
\label{sec:app_discussion}
A number of points are worth noting alongside Section~\ref{sec:results}. Using Post-LN J-Lens increases KL slightly on RWKV-6-1.6B \textsc{ar} ($5.08 \to 5.11$), \textsc{fr} on RWKV-6 ($3.75 \to 5.44$, $3.76 \to 5.63$), and held-out passages for both small RNNs ($4.29 \to 5.99$, $5.50 \to 5.51$). The cosines between $d_{\mathrm{en}}$ and $d_{\mathrm{en,wrong}}$ are correspondingly larger, around $0.71$--$0.74$, suggesting considerable compression of directions corresponding to unrelated entities. This effect is much less marked with Gemma-2-2B and RWKV-7-2.9B. The smaller reduction in $\log P_{\mathrm{nat}}$ on ablating $d_{\mathrm{nat}\perp\mathrm{en}}$ for the 32-layer models ($-0.84$, $-0.85$) is presumably because \texttt{band\_top4} covers $12.5\%$ of total layers with 6 downstream blocks (\texttt{B26}--\texttt{B31}), compared to $16.7\%$ of layers and 4 downstream blocks for the 24-layer models. The reductions in $\log P_{\mathrm{nat}}$ on ablating $d_{\mathrm{en}\perp\mathrm{nat}}$ for RWKV-7-2.9B with Raw and J-Lens ($-0.51$, $-0.34$; Table~\ref{tab:app_causal}a) are probably spurious, since ablating uncalibrated Raw $d_{\mathrm{nat}}$ increases $\log P_{\mathrm{nat}}$ by $+0.52$ for Gemma-2-2B. Finally, the positive DiD in $\mathrm{PMI}_{\mathrm{en}}$ on scaling up RWKV-7 ($+3.25$ on \textsc{ar}) is due to an increase of $+2.28$ for Known-in-Both facts, so that $\mathrm{PMI}_{\mathrm{en}}$ for all Known facts moves from $-6.51$ to $-5.16$, together with a decrease of $-0.98$ for Unknown-in-Both facts. So $\Delta\mathrm{PMI}_{\mathrm{bnd}}$ remains large and negative, at $-7.23$. Thus changes in PMI with scale give little indication of the extent to which the model uses English.

\end{document}